\documentclass[journal]{IEEEtran}
\usepackage{amsmath,amsfonts,amssymb,amsthm}
\usepackage{graphicx}
\newtheorem{theorem}{Theorem}\newtheorem{lemma}{Lemma}\newtheorem{proposition}{Proposition}
\newtheorem{corollary}{Corollary}\newtheorem{definition}{Definition}\newtheorem{assumption}{Assumption}
\newtheorem{remark}{Remark}\newtheorem{problem}{Problem}
\usepackage{algorithmic}
\usepackage{array}
\usepackage[caption=false,font=normalsize,labelfont=sf,textfont=sf]{subfig}
\usepackage{textcomp}
\usepackage{stfloats}
\usepackage{url}
\usepackage[hidelinks]{hyperref}
\usepackage{verbatim}
\usepackage{tikz}
\usetikzlibrary{calc, angles, quotes, arrows.meta}
\usepackage{balance}
\begin{document}
\title{Steering to Arrive on Time: Time-Aware Guiding Vector Fields}
\author{Nicolas Ryzhov Rando, Jesus Bautista Villar, Weijia Yao, and Hector
Garcia de Marina%
\thanks{This work was supported by the ERC Starting Grant iSwarm (101076091)
and the ERC Proof of Concept Grant AEROSENSE (101289893).}%
\thanks{Nicolas, Jesus, and Hector are with the Swarm Systems Lab, Department of
Computer Engineering, Automation and Robotics, and the Institute of Mathematics
(IMAG) at the Universidad de Granada, 18001 Granada, Spain (e-mail: nico@ugr.es;
jesusbv@ugr.es; hgdemarina@ugr.es). Weijia is with Hunan University, China.}%
}
\maketitle

\begin{abstract}
Many missions require a robot to reach a destination at a prescribed time and
heading, and a team to arrive simultaneously. This is hard when speed is not a
control input: a fixed-wing drone cruises at an efficient airspeed while the
wind changes its ground speed. Only steering can then regulate the arrival
time. On a straight path to the destination, any deviation delays the robot,
whereas a deviation from a curved path can also make it arrive earlier. Guiding
vector fields (GVFs) provide reactive path following but carry no notion of
time. This paper presents time-aware GVFs, whose time-to-go is the remaining
streamline length divided by the nominal speed. A spatial layer takes a family
of fields with curved streamlines and a common final heading, and selects the
field whose time-to-go at the initial position equals the prescribed time. A
temporal layer reduces timing errors due to disturbances or inaccurate data by
steering the robot across the streamlines, towards shorter or longer ones. We
prove that a robot flying at the nominal speed meets any feasible arrival time
with the prescribed heading. This holds under ideal heading control, and for
unicycles whose initial heading is aligned with the field. A team agrees on its
arrival time through a max-consensus before the mission and arrives
simultaneously in nominal conditions. In flight, a consensus on the times-to-go
does not increase the disagreement among the robots. Simulations with up to 100
fixed-wing drones, with and without wind, illustrate these results and their
limits.
\end{abstract}


\section{Introduction}\label{sec:intro}

\IEEEPARstart{M}{any} robotic missions specify not only \emph{where} and
\emph{in which direction} a robot must arrive, but also \emph{when}. Aerial
delivery into a time-slotted corridor, sequenced landing, cooperative
surveillance and the simultaneous arrival of a team at a rendezvous point all
require a coordinated arrival time. In the last case, all robots of the
team must also meet it simultaneously \cite{mclain2005coordination,
xargay2012time}. The
problem becomes considerably harder for vehicles that cannot choose their speed.
A fixed-wing drone must maintain its airspeed within a narrow envelope to avoid
stall, and its ground speed is further altered by wind; nonetheless, a robot of this kind
can regulate its motion through steering. Timing must therefore be
achieved
through the \emph{shape} of the path, and not through its pace.

\begin{figure}[!t]
    \centering
    \includegraphics[width=\columnwidth]{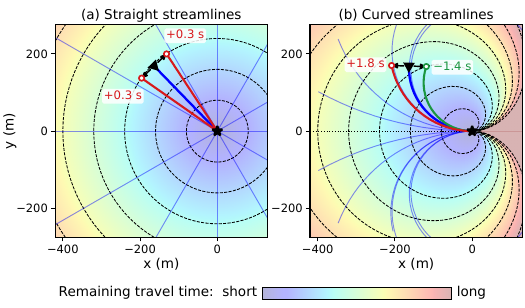}
    \caption{A robot (black triangle) flies at $16$~m/s to the target (star at
    the origin). The heat map shows the remaining travel time, and the dashed
    lines are its isochrones, drawn every $5$~s. The thin blue lines are
    streamlines, and the thick blue line is the one that the robot follows.
    (a)~Straight streamlines cross the isochrones at right angles, so a
    sideways step of $45$~m (arrows) leads to a streamline that takes $0.3$~s
    longer (red) on either side. (b)~The curved streamlines of the circular
    field of \cite{he2025novel} all reach the target with the same heading
    (dotted line), and the same step leads to a streamline that takes $1.8$~s
    longer (red) or $1.4$~s less (green).}
    \label{fig:isocronas}
\end{figure}

The key observation of this paper is geometric (Fig.~\ref{fig:isocronas}). A
robot that heads straight to its destination can only lengthen its path by
deviating from it, so it can arrive later but never earlier. On a curved
streamline of a guiding vector field, the neighboring streamlines are shorter on
one side and longer on the other, so a small sideways step changes the remaining
travel time in either direction.

\subsection{Related work}
The most common way of adding time to a motion task is trajectory tracking,
where the reference is a time-parametrized curve. Spatial progress and the
temporal index are then rigidly coupled: under significant disturbances, the
controller spends its effort eliminating the temporal lag rather than converging
to the path, and a vehicle that cannot speed up may be unable to catch up with
the reference at all \cite{mellinger2011minimum, sun2022comparative}.
Path-following guidance decouples the two objectives, and
guiding vector fields (GVFs) are a mature tool to this end
\cite{nelson2007vector, lawrence2008lyapunov, kapitanyuk2018guiding,
yao2023guiding}. A GVF prescribes a desired direction of motion at each point of
the workspace, and the resulting feedback is purely reactive and robust against
disturbances and initial position errors \cite{10.1109/TRO.2020.3043690,
YAO2020108957}; GVFs have been flight-tested on fixed-wing drones in wind
\cite{garciademarina2017guidance, 10.1109/TRO.2020.3043690}. Suitably designed
fields steer a robot to an arbitrarily small neighborhood of a point, possibly
with a prescribed final orientation \cite{panagou2010dipole, jung2016unmanned,
he2025novel}. By construction, however, a GVF carries no notion of time.
Time-varying vector fields reintroduce it by letting the target curve move
\cite{goncalves2010vector, rezende2022constructive}, but the robot must then be
able to move faster than the curve, and the arrival time is no longer a free
design variable.

When several robots must be synchronized, timing is usually handled through
coordination variables \cite{mclain2005coordination} or through
\emph{time-critical coordinated path following}, in which each vehicle follows
its own path and a consensus on the path parameters adjusts the speed profiles
of the team \cite{ghabcheloo2009coordinated, xargay2012time}.
The same principle underlies the distributed coordination of robots with GVFs,
where a virtual coordinate is shared among neighbors \cite{yao2021distributed,
yao2023guiding}, and rendezvous protocols such as the generalized Cucker--Smale
model on Riemannian manifolds \cite{li2023rendezvous}. In
\cite{ghabcheloo2009coordinated, xargay2012time, li2023rendezvous}, the timing
is regulated through the speed of the vehicles, explicitly or through
double-integrator dynamics, so their analyses assume an actuated speed. The
coordinating GVFs of \cite{yao2023guiding} have been demonstrated on fixed-wing
aircraft that do not control their ground speed, but they regulate the relative
progress of the robots along their paths, not a prescribed arrival time.

The constant-speed problem has been studied extensively in missile guidance
under the name of \emph{impact-time control}, where only the lateral
acceleration is available. The seminal law of \cite{jeon2006impact} augments
proportional navigation with a feedback of the error between the desired and the
estimated time-to-go; later works regulate this error through Lyapunov design
\cite{saleem2016lyapunov} and sliding modes \cite{kumar2015impact}, and also
constrain the impact angle \cite{lee2007guidance, kang2019generalized}.
Trajectory-shaping
laws parametrize the look angle by a polynomial \cite{tekin2017polynomial,
kang2019generalized, wang2026guaranteeing} or follow a circular arc
\cite{tsalik2019circular}, and compute the free parameters so that the path
length matches the desired time, recently also for fixed-wing drones that must
meet an arrival time and an arrival angle \cite{wang2026arrival}. For teams, the
times-to-go are synchronized by centralized \cite{jeon2010homing} or distributed
consensus protocols \cite{zhou2016distributed, li2020distributed}, including a
finite-time max-consensus in which pursuers
switch between a straight line and a circular arc \cite{11004631}.
Bounded-curvature planning for Dubins vehicles characterizes time-optimal paths
as concatenations of circular arcs and straight segments, for interception
\cite{zheng2021time} and for simultaneous arrival
\cite{shanmugavel2010cooperative, xiao2026curvature}. These works establish that a constant-speed vehicle can regulate its arrival time
by bending its path, and they share with our approach the use of a time-to-go
error as the regulated variable. However, each law is derived for a single
engagement geometry, i.e., a given range, line of sight and heading error, and
computes a single reference path from it. The time-to-go
is then typically \emph{estimated} with approximations that are accurate only
for small heading errors, while trajectory-shaping and Dubins-based methods rely
on root finding or on switching among path primitives. The timing feedback is
therefore not defined uniformly over the plane, and none of these methods
exploits what a GVF offers: a feedback defined at every position, whose
streamlines all converge to the destination with the desired orientation.

Closest to our construction, inverse-kinematics GVFs split the reference
velocity into a component along the path and a perpendicular one, and use the
latter to shape the transient of a level-set error
\cite{zhou2025inversekinematicsguidingvector}. We exploit the same decomposition
but allocate the perpendicular component geometrically, so that the time-to-go
is the remaining streamline length divided by the nominal speed, rather than an
estimate, and the timing becomes a property of the field itself.

\subsection{Contributions}
In this paper we bring time into GVF guidance for robots whose speed is not
actuated. A \emph{temporal} layer steers the robot away from the streamline of
a given field by a regulation angle that corrects the timing error, and a
\emph{spatial} layer chooses the field itself, among a family that converges to
the destination with the desired final orientation, so that the prescribed
arrival time is met by geometry alone. Our main contributions are as follows.
\begin{itemize}
    \item \emph{Field-agnostic timing correction.} We define the time-to-go of
    an admissible GVF as the remaining streamline length divided by the nominal
    speed, show that following the field at that speed leaves the timing error
    unchanged, and derive a closed-form steering deviation that is continuously
    differentiable for any timing error and under which the error does not
    increase.
    \item \emph{Arrival time by field selection.} Selecting, within an
    assignment-capable family, the field whose time-to-go at the initial
    position equals the prescribed time yields a zero timing error from the
    start. We construct such families by rotating scale-invariant base fields,
    and we prove that they attain the feasible arrival times with the prescribed
    final heading.
    \item \emph{Unicycle robots.} The guarantees extend to unicycles with a
    heading controller whose feedforward is available in closed form, when the
    initial heading is aligned with the reference. A mismatch perturbs the
    timing by at most an amount inversely proportional to the gain of the
    heading loop.
    \item \emph{Teams of robots.} Instead of regulating the speed, as in
    time-critical coordinated path following, or agreeing in flight
    \cite{11004631}, our robots choose a common arrival time through a
    max-consensus before the mission and select the fields that match it, so
    that they arrive simultaneously in nominal conditions without communication
    in flight. A reactive consensus on the times-to-go does not increase the
    disagreement caused by inaccurate data, and the same construction schedules
    arrivals with individual final headings.
\end{itemize}

\section{Preliminaries and problem formulation}\label{sec:prelim}

\subsection{Notation}
$\mathbb R$ and $\mathbb R_{\ge0}$ denote the real and non-negative real
numbers. Heading directions live on the unit circle $\mathbb S^1=\{x\in
\mathbb R^2:\|x\|=1\}$, and $\angle w$ is the angle of $w\in\mathbb S^1$. The gradient
of a differentiable scalar field $h$ is $\nabla h$, and
$E:=\left[\begin{smallmatrix}0&-1\\1&0\end{smallmatrix}\right]$ is the rotation
by $+\pi/2$, so that $w^\perp:=E w$ and $\operatorname{sgn}$ is the sign
function. Unless stated otherwise, the target is placed at the origin,
$p_d=[0,0]^\top$.

\subsection{Guidance dynamics}
As is customary in vector-field guidance, we do not control forces directly but
a guidance layer. We consider that the vehicle is a point $p(t)\in\mathbb R^2$
traveling at a non-actuated ground speed $s(t)>0$, which may vary in time, with
the kinematics
\begin{equation}\label{eq:generic_dyn}
    \dot p=s\,\hat v,\qquad \hat v=[\cos\theta,\sin\theta]^\top\in\mathbb S^1,
\end{equation}
where $\theta$ is the heading angle and we omit the time argument of $p$, $s$
and $\theta$. We consider $\theta$ as the direction of the ground velocity
$\dot p$ (the course angle), not the attitude yaw angle, since the two differ in
the presence of wind. Two actuation models are used. In the \emph{ideal} model
the direction is the input,
\begin{equation}\label{eq:uv}
    \hat v=u,\qquad u\in\mathbb S^1,
\end{equation}
which assumes instantaneous heading alignment and simplifies the design. In the
\emph{unicycle} model the input is the heading rate,
\begin{equation}\label{eq:utheta}
    \dot\theta=\omega,\qquad \omega\in\mathbb R,
\end{equation}
and alignment becomes an asymptotic tracking process. The model
\eqref{eq:utheta} imposes no bound on $\omega$, so the analysis does not model
turn-rate limits or input saturation, and the speed $s$ is not a control input:
all timing regulation is delegated to steering.

Let $s^*>0$ be a known \emph{nominal speed}, e.g., the cruise airspeed of a
fixed-wing drone. We say that the robot flies \emph{at the nominal speed} when
its ground speed is constant and equal to $s^*$, i.e., $s(t)\equiv s^*$, as the
drone does without wind. This is the condition under which we plan the mission
and prove the arrival-time guarantees, and the results that rely on this
condition state $s\equiv s^*$ explicitly. The guidance law itself does not
require the nominal speed, since the law does not actuate the speed. As we will
see in
Sections~\ref{sec:toolbox} and~\ref{sec:rotation}, a deviation of $s(t)$ from
$s^*$, as under wind, enters the timing error as a drift, to which the temporal
layer reacts by steering, and the error left by a transient deviation does not
increase afterwards. For a persistent deviation, Sections~\ref{sec:multi}
and~\ref{sec:simulations} show where this correction is effective and where it
is not, with simulations under a constant wind.

\subsection{Problem statement}

\begin{problem}\label{prob:ideal_guidance}
Consider a robot modeled by \eqref{eq:generic_dyn} with $t_0=0$ and initial
position $p_0$, a prescribed arrival time $T_d>0$ and a desired final
orientation $\hat v^*\in\mathbb S^1$. We call $T_d$ \emph{feasible} if
$T_d>\|p_0-p_d\|/s^*$, i.e., if it exceeds the travel time of the straight
segment at the nominal speed $s^*$. Design a reference direction
$u = \chi^*(p,t)\in\mathbb S^1$ for \eqref{eq:uv} such that, whenever $T_d$ is
feasible:
\begin{enumerate}
    \item \emph{(arrival)} the trajectory reaches $p_d$ at a finite time $t_a$,
    i.e., $p(t)\to p_d$ as $t\to t_a$;
    \item \emph{(orientation)} $\hat v(t)\to\hat v^*$ as $t\to t_a$;
    \item \emph{(timing)} $t_a=T_d$.
\end{enumerate}
\end{problem}

\begin{definition}[Arrival ray]\label{def:arrival_ray}
Given the target $p_d$ and the final orientation $\hat v^*$ of
Problem~\ref{prob:ideal_guidance}, the \emph{arrival ray} is the half-line
$\mathcal R:=\{p_d-\rho\,\hat v^*:\rho>0\}$.
\end{definition}

From $\mathcal R$, travelling straight to $p_d$ already meets the orientation
requirement, since the direction to $p_d$ is $\hat v^*$; from any other
position, the straight segment, which is the only path of length
$\|p_0-p_d\|$, arrives with a different heading.

\section{Temporal layer: regulating the time-to-go}\label{sec:toolbox}

We approach Problem~\ref{prob:ideal_guidance} with GVFs, which yield reactive
path following that is robust against disturbances \cite{reactivegvf,
pathplanningislame}, and we build the solution in two layers. This section
presents the temporal layer: for a given field, it defines the time-to-go and
the timing error, and it designs the reference direction that steers the robot
across the streamlines to reduce this error. This layer alone does not
guarantee the arrival time, because each field fixes its own time-to-go at
$p_0$. Section~\ref{sec:rotation} completes the solution with the spatial
layer, which selects the field. We start with the fields that we consider, and
we call a GVF \emph{admissible} if it meets the following spatial and
regularity conditions.

\begin{definition}[Admissible GVF]\label{def:adm_gvf}
Let $\Omega\subseteq\mathbb R^2\setminus\{p_d\}$ be open and connected. A unit
field $\hat f\in\mathcal C^2(\Omega;\mathbb S^1)$ is an \emph{admissible GVF} if,
for every $p\in\Omega$, the maximal integral curve $q(\varrho)$ of $\hat f$ with
$q(0)=p$, parametrized by its arc length $\varrho$, is defined on
$[0,\ell(p))$ with $\ell(p)<\infty$, stays in $\Omega$, and satisfies
$q(\varrho)\to p_d$ and $\hat f(q(\varrho))\to\hat v^*$ as $\varrho\to\ell(p)$,
where $\ell\in\mathcal C^2(\Omega)$.
The same definition applies when $\Omega$
is an open connected subset of the covering space of $
\mathbb R^2\setminus\{p_d\}$, whose points are the pairs $(r,\iota)$ of the distance to
$p_d$ and the unwrapped polar angle. In that case, $\hat f$ and $\ell$ are
functions of $(r,\iota)$.

\end{definition}

Definition~\ref{def:adm_gvf} collects the arrival and orientation requirements
of Problem~\ref{prob:ideal_guidance} and the regularity needed to differentiate
$\ell$. We write $p\in\Omega$ in both the planar and the covering-space case,
since the covering map is a local isometry.

\subsection{Time-to-go and timing error}

Let $\hat f$ be an admissible GVF on $\Omega$ and $s^*>0$ the nominal speed,
and assign to each $p\in\Omega$ the path to $p_d$ along the integral curve of
$\hat f$, of length $\ell(p)$.

\begin{definition}[Time-to-go]\label{def:ttg}
The \emph{time-to-go} (TTG) associated with $\ell$ and $s^*$ is the scalar
function
\begin{equation}\label{eq:ttg_def}
    \eta:\Omega\to\mathbb R_{>0},\qquad
    \eta(p):=\frac{\ell(p)}{s^*}\ \ge\ \frac{\|p-p_d\|}{s^*},
\end{equation}
where the bound holds because the path assigned to $p$ is at least as long as
the straight segment to $p_d$, with equality only if it is that segment.
\end{definition}
The TTG measures, e.g., in seconds, how much flight time remains from $p$ to
$p_d$: it is the duration of the
assigned path traversed at the nominal speed $s^*$. The level sets
\begin{equation}\label{eq:isochrone}
    \mathcal C_c:=\{p\in\Omega:\eta(p)=c\},\qquad c>0,
\end{equation}
are the \emph{isochrones}: $\mathcal C_c$ contains positions with $c$ seconds of
nominal flight time remaining (Fig.~\ref{fig:isocronas}), and they contract
towards $p_d$ as $c\to0$.

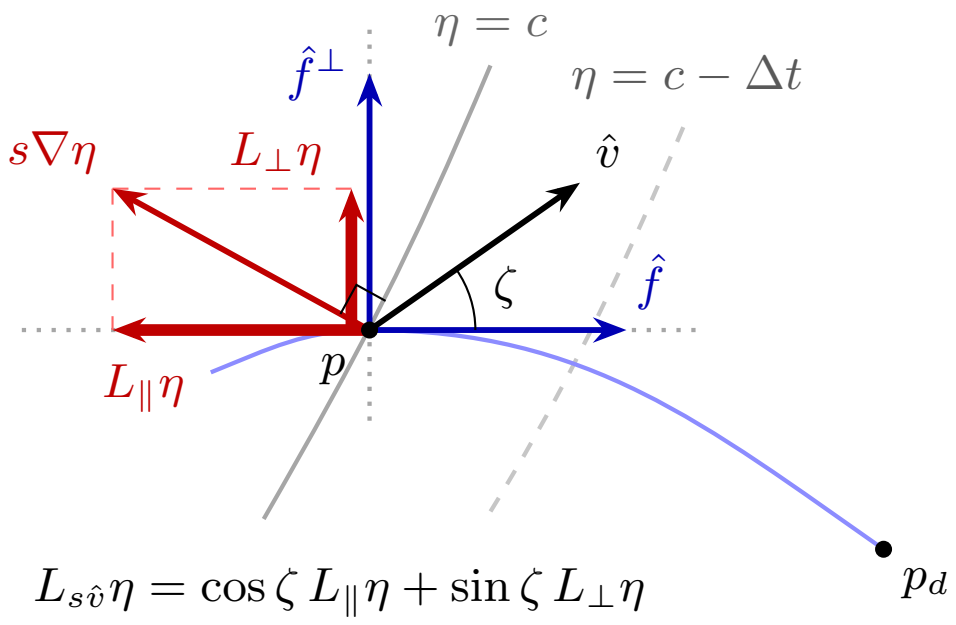
\begin{figure}[!t]
\centering
\begin{tikzpicture}[scale=1.0,>={Stealth[length=2.2mm]},
  vec/.style={->,line width=1.1pt},
  lbl/.style={font=\small}]
  \coordinate (P)  at (0,0);
  \coordinate (G)  at (-1.7,0.935);
  \coordinate (F)  at (1.7,0);
  \coordinate (FP) at (0,1.7);
  \coordinate (V)  at ({1.7*cos(35)},{1.7*sin(35)});
  \coordinate (T)  at (0.482,0.876);
  \draw[gray!70,thick] (-0.70,-1.25) .. controls (-0.05,-0.12) and (0.25,0.45)
  .. (0.80,1.75)
        node[above,lbl,gray!80!black] {$\eta=c$};
  \draw[gray!45,thick,dashed] (0.80,-1.20) .. controls (1.20,-0.55) and
  (1.55,0.10) .. (2.10,1.40)
        node[above,lbl,gray!70!black] {$\eta=c-\Delta t$};
  \draw[blue!45,thick] (-1.05,-0.28) to[out=22,in=180] (P) to[out=0,in=145]
  (3.4,-1.45);  \fill (3.4,-1.45) circle (1.6pt) node[below right,lbl] {$p_d$};
  \draw[black!35,dotted,thick] (-2.3,0) -- (2.2,0);
  \draw[black!35,dotted,thick] (0,-0.6) -- (0,2.0);
  \draw[red!60,dashed] (G) -- (-1.7,0);
  \draw[red!60,dashed] (G) -- (-0.12,0.935);
  \draw[vec,red!75!black,line width=2.2pt] (P) -- (-1.7,0)
        node[pos=0.88,below=2pt,lbl,red!75!black] {$L_\parallel\eta$};
        \draw[vec,red!75!black,line width=2.2pt] (-0.12,0) -- (-0.12,0.935);
  \node[vec,lbl,red!75!black] at (-0.62,1.17) {$L_\perp\eta$};
  \draw[vec,blue!70!black] (P) -- (F)  node[above,lbl] {$\quad \hat f$};
  \draw[vec,blue!70!black] (P) -- (FP) node[left,lbl] {$\hat f^\perp$};
  \draw[vec,black] (P) -- (V) node[above right=-1pt,lbl] {$\hat v$};
  \draw[vec,red!75!black] (P) -- (G) node[above left=-1pt,lbl] {$s\nabla\eta$};
  \pic[draw,angle radius=7mm,"$\zeta$",angle eccentricity=1.35,lbl]
  {angle=F--P--V};
  \pic[draw,angle radius=2.2mm] {right angle=G--P--T};
  \fill (P) circle (1.6pt) node[below left=1pt,lbl] {$p$};
  \node[lbl,anchor=north west] at (-2.35,-1.45)
     {$L_{s\hat v}\eta=\cos\zeta\,L_\parallel\eta+\sin\zeta\,L_\perp\eta$};
\end{tikzpicture}
\caption{Geometry of the Lie derivatives at a point $p$. The gradient
$s\nabla\eta$ is normal to
the isochrone $\eta=c$ through $p$, and its components in the frame $(
\hat f,\hat f^\perp)$ of the
field are $L_\parallel\eta$ and $L_\perp\eta$; at nominal speed
$L_\parallel\eta=-1$
(Lemma~\ref{lem:neutral}), so moving along the streamline (blue) lowers the
time-to-go at one
second per second. Steering the velocity by $\zeta$ changes the rate to
$L_{s\hat v}\eta$, a
combination of both components, and the timing sensitivity $L_\perp\eta$
measures how much this
deviation can speed up or delay the arrival.}
\label{fig:lie}
\end{figure}

Given a prescribed arrival time $T_d>0$, we define the temporal error
\begin{equation}\label{eq:err_def}
    e(p,t):=\eta(p)-\eta^*(t),\qquad \eta^*(t):=T_d-t.
\end{equation}
Its derivative along \eqref{eq:generic_dyn} with $\dot p=s\,u$ and $u\in
\mathbb S^1$ is $\dot e=s\nabla\eta^\top u+1$. Let $L_\varsigma\eta:=\nabla\eta^\top
\varsigma$ denote the Lie derivative of $\eta$ along a vector field $\varsigma$.
Writing $u=\cos\zeta\,\hat f+\sin\zeta\,\hat f^\perp$ (i.e., steering by a
\emph{regulation angle} $\zeta$ relative to the flow $\hat{f}$) leads to

\begin{equation}\label{eq:err_dyn}
    \dot e=L_\parallel\eta\cos\zeta+L_\perp\eta\sin\zeta+1,
\end{equation}
\begin{equation}\label{eq:AB_def}
\left\{
\begin{aligned}
    L_\parallel\eta&:=L_{s\hat f}\,\eta=s\,\nabla\eta^\top\hat f\\
    L_\perp\eta&:=L_{s\hat f^\perp}\eta=s\,\nabla\eta^\top\hat f^\perp
\end{aligned}
\right. ,
\end{equation}
where $L_\parallel\eta$ and $L_\perp\eta$ are the Lie derivatives of $\eta$
along $s\hat f$ and $s\hat f^\perp$, illustrated in Fig.~\ref{fig:lie}; by
linearity this reads $\dot e=L_{s\hat v}\eta+1$.

For an admissible GVF, the component $L_\parallel\eta$ does not depend on the
field, as the next lemma shows.

\begin{lemma}[Flow neutrality]\label{lem:neutral}
Let $\hat f$ be an admissible GVF, $\hat f^\perp:=E\hat f$ with $E$ the $+\pi/2$
rotation.
Then $L_\parallel\eta\equiv-s/s^*$ on $\Omega$. In particular
$L_\parallel\eta\equiv-1$ when $s=s^*$, and
$s\|\nabla\eta\|=\sqrt{(L_\parallel\eta)^2+(L_\perp\eta)^2}$.
\end{lemma}
\begin{IEEEproof}
Along the integral curve of $\hat f$ through $p$, parametrized by arc length,
the remaining arc length decreases at unit rate, so the derivative of $\ell$
along $\hat f$ is $-1$: $\nabla\ell^\top\hat f=-1$, i.e.,
$s^*\nabla\eta^\top\hat f=-1$.
\end{IEEEproof}

Lemma~\ref{lem:neutral} is the structural fact behind everything that follows:
\emph{moving along the flow at the nominal speed makes the time-to-go decrease
at exactly one second per second}. The only temporal actuation left to a
constant-speed vehicle is lateral, and its effect is measured by $L_\perp\eta$.

\subsection{Timing sensitivity}

\begin{definition}[Timing sensitivity]\label{def:gain}
The scalar $L_\perp\eta$ in \eqref{eq:AB_def} is the \emph{timing sensitivity}
of $\hat f$: it is both
the sensitivity of the time-to-go to a lateral displacement and, by
\eqref{eq:err_dyn}, the
sensitivity of the timing error to the steering deviation,
$L_\perp\eta=\partial\dot e/\partial\zeta$ at $\zeta=0$.
The GVF is \emph{time-regulating} at $p$ if $L_\perp\eta(p)\neq0$. A field with
$L_\perp\eta\equiv0$ has zero first-order timing sensitivity
(Remark~\ref{rem:curvature}).
\end{definition}

\begin{definition}[Neutral set]
    We define the \emph{neutral set} of a \emph{time-regulating} GVF as
    $\mathcal Z:=\{p\in\Omega:L_\perp\eta(p)=0\}$, where the timing sensitivity
    vanishes.
\end{definition}

In practice, it is feasible to choose a GVF with $\mathcal{Z}$ being a set of
measure zero. However, \emph{Euclidean fields} are a poor choice, as the next
remark shows.

\begin{remark}[Timing sensitivity and streamline curvature]\label{rem:curvature}
For the Euclidean field $\hat f(p)=-(p-p_d)/\|p-p_d\|$
(Fig.~\ref{fig:isocronas}(a)), the streamlines are
straight lines and the time-to-go is $\eta(p)=\|p-p_d\|/s^*$. Then
$\nabla\eta=-\hat f/s^*$, so $L_\parallel\eta=-s/s^*$ and $L_\perp\eta\equiv0$,
and \eqref{eq:err_dyn} gives $\dot e=1-(s/s^*)\cos\zeta$. At the nominal speed,
$\dot e=1-\cos\zeta\ge0$. Hence a deviation from this field can only delay the
robot (the straight path is already the shortest one), and only at second order
in $\zeta$. The regulation proposed in this paper does not use this
second-order effect: it acts through $L_\perp\eta$ only and is switched off
where $L_\perp\eta=0$. The timing sensitivity itself arises from the curvature of the
streamlines of the field, not from that of the robot trajectory: if
$L_\perp\eta\equiv0$ on an open set, then Lemma~\ref{lem:neutral} gives
$\nabla\ell=-\hat f$ there, and the integral curves of such a unit gradient
field are straight lines.
\end{remark}

\subsection{Regulation angle}\label{subsec:regulation}

We regulate the timing error by prescribing the rate of the time-to-go, i.e.,
by solving the \emph{steering constraint}
\begin{equation}\label{eq:steer}
    L_\parallel\eta\cos\zeta+L_\perp\eta\sin\zeta=\dot\eta_d
\end{equation}
for a commanded value $\dot\eta_d$. The left-hand side is the projection of the
gradient $s\nabla\eta$ on the unit vector $\hat v$ (Fig.~\ref{fig:lie}), so
\eqref{eq:steer} reads
\begin{equation}\label{eq:steer_polar}
    s\nabla\eta^\top\hat v=R\cos(\zeta-\zeta_\nabla)=\dot\eta_d,
\end{equation}
where $R:=\sqrt{(L_\parallel\eta)^2+(L_\perp\eta)^2}=s\|\nabla\eta\|$ and
$\zeta_\nabla$ is the angle of $\nabla\eta$ measured from $\hat f$, i.e.,
$R\cos\zeta_\nabla=L_\parallel\eta$ and $R\sin\zeta_\nabla=L_\perp\eta$. Since
steering only redirects the velocity, the left-hand side sweeps exactly the
interval $[-R,R]$ as $\zeta$ varies. A command with $|\dot\eta_d|>R$ asks the
time-to-go to change faster than any heading allows, which we call
\emph{saturation}. For $|\dot\eta_d|<R$ there are two roots,
$\zeta=\zeta_\nabla\pm\arccos(\dot\eta_d/R)$, the two headings symmetric about
$\nabla\eta$ that produce the same rate, and a formula for $\zeta$ must select
one of them, which we call a \emph{branch}. At
$|\dot\eta_d|=R$ the roots merge and $\zeta$ stops being differentiable in
$\dot\eta_d$, so an arbitrarily small change of the command would demand an
arbitrarily fast turn, and the command must stay away from $\pm R$.

Two facts shape the design. First, the two signs of the timing error are not
symmetric. An early robot, with $e\le0$, must \emph{delay}, which moves
$\dot\eta_d$ from $L_\parallel\eta$ towards zero, inside the interval, so there
is always room. A late robot, with $e>0$, must \emph{recover} time, which moves
$\dot\eta_d$ towards $-R$, and the available margin $R-|L_\parallel\eta|$
vanishes as $L_\perp\eta\to0$: where moving sideways does not change the
time-to-go, lost time cannot be made up. Second, the correction cannot be
applied in full on the neutral set. With $\dot\eta_d=L_\parallel\eta+\nu$ for a
correction rate $\nu$, on $\mathcal Z$ and at nominal speed \eqref{eq:steer}
reads $\cos\zeta=1-\nu$. A late robot ($\nu<0$) then has no root, and an early
one ($\nu>0$) has the roots $\zeta=\pm\arccos(1-\nu)$, so the root closest to
the flow, on the side given by the sign of $L_\perp\eta$, jumps by
$2\arccos(1-\nu)$ as the robot crosses $\mathcal Z$ (by $120^\circ$ for
$\nu=0.5$), which no vehicle of bounded turn rate can follow. The following
definition accounts for both facts, with an asymmetric rate function and a
scheduling that switches the correction off on $\mathcal Z$.

\begin{definition}[Rate function and scheduling]\label{def:rate_sched}
Let $\kappa>0$, $\nu_{\max}\in(0,2)$, $\vartheta\in(0,1)$, $b>0$, and
\begin{equation}\label{eq:gamma_late}
    \Gamma:=-|L_\parallel\eta|+\sqrt{(L_\parallel\eta)^2+\vartheta\,((L_\perp\eta)^2+b^2)}>0
    .
\end{equation}
The \emph{rate function}\footnote{The rate function also depends on the position
and the speed of the robot through $\Gamma$, so that $\nu=\nu(p,s,e)$.
Throughout the paper, we choose the level of verbosity on writing variable
dependencies such as from $\nu(p,s,e)$ to $\nu(e)$ or $\nu$ depending on the
context.} $\nu$ and the \emph{neutral-set scheduling} $\lambda$ are
\begin{equation}\label{eq:nu_lambda}
    \nu(e):=\begin{cases}-\nu_{\max}\tanh\!\big(\tfrac{\kappa
    e}{2\nu_{\max}}\big), & e\le0,\\[2pt]
    -\Gamma\tanh\!\big(\tfrac{\kappa e}{2\Gamma}\big), & e>0,\end{cases}
    \quad
    \lambda:=\frac{(L_\perp\eta)^2}{(L_\perp\eta)^2+b^2},
\end{equation}
and the \emph{desired rate} of the time-to-go is
$\dot\eta_d:=L_\parallel\eta+\lambda\,\nu$, the
value that $L_{s\hat v}\eta$, and hence $\dot\eta$, is required to take.
\end{definition}

For an admissible GVF at the nominal speed, Lemma~\ref{lem:neutral} turns
$\dot\eta=\dot\eta_d$ into $\dot\eta=-1+\lambda\nu$, so $\nu$ is the commanded
\emph{correction rate}, i.e., the seconds of timing error removed per second of
travel, and $\dot e=\lambda\nu$. Since $-G\tanh(\kappa e/2G)$ has slope
$-\kappa/2$ at $e=0$ for any bound $G$, small errors decay with time constant
$2/(\kappa\lambda)$ while $\lambda$ is approximately constant. The bound
$\nu_{\max}$ limits the delay rate of an early robot, $\dot\eta<-1+\nu_{\max}$,
so the time-to-go keeps decreasing for $\nu_{\max}\le1$ and may temporarily
increase for $\nu_{\max}\in(1,2)$, the limit $2$ corresponding to flying
straight up the gradient of $\eta$. The bound $\Gamma$ is the largest recovery
rate of a late robot. It behaves as $\vartheta((L_\perp\eta)^2+b^2)/2$ for small
$|L_\perp\eta|$ and as $\sqrt\vartheta\,|L_\perp\eta|$ for large
$|L_\perp\eta|$, and the fraction $1-\vartheta$ of the recovery margin is
reserved against saturation. The scheduling $\lambda$ is the fraction of the
correction that the field allows, close to $1$ where $|L_\perp\eta|\gg b$. It
vanishes on $\mathcal Z$ like $(L_\perp\eta/b)^2$, so there
$\dot\eta_d=L_\parallel\eta$ and $\zeta=0$ is the unique root of
\eqref{eq:steer}, approached continuously from both sides. The price is that
the timing error is not corrected in a band around $\mathcal Z$ of width set by
$b$, which is unavoidable because $L_\perp\eta=\partial\dot e/\partial\zeta$
vanishes there.

Both branches of $\nu$ have slope $-\kappa/2$ and vanishing second derivative at
$e=0$, so $\nu$ is $\mathcal C^1$. Moreover, $\nu(0)=0$, $e\nu<0$ for $e\neq0$,
$|\nu|\le\frac{\kappa}{2}|e|$, $\nu$ is strictly decreasing in $e$ for fixed $p$
and $s$, $|\nu|<\nu_{\max}$ for $e\le0$ and $|\nu|<\Gamma$ for $e>0$. These are
the only properties that the results below use, so any rate function with them
would serve; the hyperbolic tangent meets them with a single gain and saturates
at the admissible bounds.

Under \eqref{eq:utheta}, the reference heading can be tracked only if it is
continuously differentiable along the trajectory, so that its rate exists. The
following lemma shows that the regulation angle meets this requirement.

\begin{lemma}[Regulation angle]\label{lem:zeta}
Let $\nu_{\max}<2|L_\parallel\eta|$ and set
$D:=(L_\perp\eta)^2-\lambda\nu(2L_\parallel\eta+\lambda\nu)=(L_\parallel\eta)^2+(L_\perp\eta)^2-\dot\eta_d^2$
and
\begin{equation}\label{eq:zeta_def}
    \zeta:=\begin{cases}2\arctan\!\left(\dfrac{\lambda\nu}{L_\perp\eta+\operatorname{sgn}(L_\perp\eta)
    \sqrt D}\right), & L_\perp\eta\neq0,\\[6pt] 0, & L_\perp\eta=0.\end{cases}
\end{equation}
Then, for every state:
\begin{enumerate}
    \item $D\ge (L_\perp\eta)^2$ if $e\le0$ and
    $D\ge(1-\vartheta)(L_\perp\eta)^2$ if $e>0$; in particular $D>0$ whenever
    $L_\perp\eta\neq0$, so no saturation occurs for any value of $e$;
    \item $\zeta$ solves \eqref{eq:steer}, and $\zeta=0$ whenever
    $L_\perp\eta=0$ or $e=0$;
    \item $\zeta=2\arctan\big(\nu L_\perp\eta/[((L_\perp\eta)^2+b^2)(1+
    \sqrt Q)]\big)$ with
    $Q:=1-\nu(2L_\parallel\eta+\lambda\nu)/((L_\perp\eta)^2+b^2)\ge1-\vartheta$,
    so $\zeta$ is $\mathcal C^1$ wherever $L_\parallel\eta$, $L_\perp\eta$ and
    $e$ are $\mathcal C^1$, including across $\mathcal Z$, and a single root is
    selected by the formula itself;
    \item
    $\operatorname{sgn}\zeta=\operatorname{sgn}(\nu)\operatorname{sgn}(L_\perp\eta)$
    and $|\zeta|\le|\nu||L_\perp\eta|/b^2$ for $e\le0$,
    $|\zeta|\le2|\nu||L_\perp\eta|/\big((1+\sqrt{1-\vartheta})\,b^2\big)$ for
    $e>0$.
\end{enumerate}
\end{lemma}

\begin{IEEEproof}
    See Appendix~\ref{app:lemma2}.
\end{IEEEproof}

To proceed, we build the reference velocity direction of
Problem~\ref{prob:ideal_guidance} by rotating the field itself by the
\emph{regulation angle} $\zeta$:
\begin{equation}\label{eq:chi_star}
    \chi^*(p,t):=\cos\zeta(p,t)\,\hat f(p)+\sin\zeta(p,t)\,\hat f^\perp(p),
\end{equation}
where $\zeta(p,t)$ is the angle \eqref{eq:zeta_def} evaluated at
$L_\parallel\eta(p)$,
$L_\perp\eta(p)$ and the timing error $e(p,t)=\eta(p)-(T_d-t)$. The reference is
thus a feedback
of the position, with an explicit dependence on time through the timing error
only.
At the nominal speed, Lemma~\ref{lem:neutral} and \eqref{eq:err_dyn}
then give the closed-loop
error dynamics:
\begin{equation}\label{eq:edot}
    \dot e=\lambda(p)\,\nu(e),
\end{equation}
whose right-hand side vanishes at $e=0$. For a general speed $s$, the same steps
give $\dot e=1-s/s^*+\lambda\nu$, i.e., \eqref{eq:edot} acquires the drift
$1-s/s^*$. The initial error $e(0)=\eta(p_0)-T_d$ vanishes if the robot travels
a field whose time-to-go at $p_0$ equals the prescribed time, which is the
choice made by the spatial layer of Section~\ref{sec:rotation}, while the rest
of the field remains defined and guides the robot if a disturbance pushes it off
its streamline.

\section{Spatial layer: fields for any arrival time}\label{sec:rotation}

This section completes the solution of Problem~\ref{prob:ideal_guidance}, at
the nominal speed, in two steps. Section~\ref{subsec:assign} reduces the problem to a geometric one:
if we have a family of admissible fields whose time-to-go at $p_0$ varies
continuously and monotonically with one parameter, then selecting the member
whose time-to-go at $p_0$ equals $T_d$ makes the robot arrive on time by
following a streamline, with the temporal layer idle. This first result does
not say whether such a family exists, nor which arrival times it reaches.
Sections~\ref{subsec:scale} and~\ref{subsec:rot_family} answer both questions
by construction: we tilt the flow of a scale-invariant base field by an angle
set by one scalar, and show that the resulting family reaches every feasible
arrival time with the prescribed final heading, from any start off the arrival
ray. Under a condition on the base field, the turn rate also remains bounded
when the family lengthens the path. Section~\ref{subsec:examples} gives
examples of base fields.

\subsection{Time assignment by field selection}\label{subsec:assign}

A single field cannot meet an arbitrary prescribed time: exactly one streamline
leaves $p_0$, and a drone that flies it at speed $s^*$ arrives at
$\eta(p_0)=\ell(p_0)/s^*$ and at no other time. In this sense, every field
carries its own schedule, encoded in its isochrones. A mismatch
$T_d\neq\eta(p_0)$ could be absorbed by the regulation angle, but only at the
bounded rate $|\dot e|=\lambda|\nu|<\max(\nu_{\max},\Gamma)$, which vanishes
near the neutral set, and at the cost of flying away from the streamlines. We
therefore treat the arrival time as a \emph{geometric} degree of freedom and
meet it by changing the field, within a family whose time-to-go at $p_0$ varies
continuously and strictly monotonically with a scalar parameter, so that exactly
one member meets each attainable $T_d$.

\begin{definition}[Assignment-capable family]\label{def:family}
Let $\Sigma \subseteq \mathbb{R}$ be an interval. A family $\{
\hat f_\sigma\}_{\sigma\in\Sigma}$ of admissible GVFs on a common domain containing
$p_0$ is \emph{assignment-capable at $p_0$} if $\sigma\mapsto\eta_\sigma(p_0)$
is continuous and strictly monotone.
\end{definition}

\begin{theorem}[Time assignment]\label{thm:assign}
Let $s\equiv s^*$, let $\{\hat f_\sigma\}$ be assignment-capable at $p_0$ and
let $T_d\in\mathcal T(p_0):=\{\eta_\sigma(p_0):\sigma\in\Sigma\}$. Then there is
a unique member of the assignment-capable family of GVFs, identified by
$\sigma^\star$, such that $\eta_{\sigma^\star}(p_0)=T_d$, and the closed loop
\begin{equation}\label{eq:closed_loop}
    \dot p=s^*\chi^*(p,t),\qquad p(0)=p_0,
\end{equation}
built on $\hat f_{\sigma^\star}$ has a unique solution, along which
\begin{equation}\label{eq:assign_result}
    e(t)\equiv0,\, \zeta\big(p(t),t\big)\equiv0, \,
    \chi^*\big(p(t),t\big)\equiv\hat f_{\sigma^\star}\big(p(t)\big), \, t_a=T_d,
\end{equation}
i.e., the vehicle follows the streamline of $\hat f_{\sigma^\star}$ through
$p_0$ and arrives exactly at the prescribed time. Moreover $
\mathcal T(p_0)\subseteq[\|p_0-p_d\|/s^*,\infty)$.
\end{theorem}
\begin{IEEEproof}
Existence and uniqueness of $\sigma^\star$ follow from the intermediate value
theorem and strict
monotonicity. Since $\hat f_{\sigma^\star}\in\mathcal C^2$ and
$\eta_{\sigma^\star}\in\mathcal C^2$,
the functions $L_\parallel\eta$, $L_\perp\eta$ and $e(p,t)$ are $\mathcal C^1$,
and by item~3 of
Lemma~\ref{lem:zeta}, so is $\zeta(p,t)$; the right-hand side of
\eqref{eq:closed_loop} is therefore
$\mathcal C^1$ in $(p,t)$ and the solution is unique while it stays in $\Omega$.
Along it,
$e(t):=e(p(t),t)$ satisfies $e(0)=\eta_{\sigma^\star}(p_0)-T_d=0$ and solves the
scalar equation
\eqref{eq:edot}, whose right-hand side is $\mathcal C^1$ in $e$ and vanishes at
$e=0$, so
$e\equiv0$ by uniqueness. Hence $\nu\equiv0$ and, by Lemma~\ref{lem:zeta},
$\zeta\equiv0$, so $\chi^*\equiv\hat f_{\sigma^\star}$ and the trajectory is the
streamline through $p_0$, whose travel time at speed $s^*$ is
$\eta_{\sigma^\star}(p_0)=T_d$ by Definition~\ref{def:adm_gvf}. The last claim
follows from the bound in \eqref{eq:ttg_def}.
\end{IEEEproof}

\begin{remark}[Avoidance, not correction]\label{rem:assign_scope}
Theorem~\ref{thm:assign} does not regulate the timing error: it nullifies it, by
choosing a field for which the error is zero to begin with, so the temporal
layer is idle in nominal conditions ($\zeta\equiv0$). Starting exactly at
$e_0=0$ is, however, not required. Under the hypotheses of
Theorem~\ref{thm:assign}, $e=0$ is an equilibrium of \eqref{eq:edot} and
$e\nu<0$, so the sign of $e$ is preserved and $|e|$ never increases:
\begin{equation}\label{eq:e_interval}
\begin{split}
        e(t)\in\big[\min(e_0,0),\,\max(e_0,0)\big]\quad\text{for all }t, \\
    t_a-T_d=e(t_a)\in\big[\min(e_0,0),\,\max(e_0,0)\big].
\end{split}
\end{equation}
An initial error caused, for instance, by an inaccurate measurement of $p_0$ or
by the tolerance of the computation of $\sigma^\star$ can therefore only shrink,
and it decays wherever $\lambda>0$; the same holds for an error injected by a
transient disturbance. For the scale-invariant fields of
Section~\ref{subsec:scale}, we will see that the corrected trajectory stays
within a sector of bearings, which keeps it inside the domain of the field when
that sector lies in it. Since a late robot recovers time more slowly
than an early one delays (Definition~\ref{def:rate_sched}), it is prudent to
plan with a \emph{margin}: choosing the member with
$\eta_{\sigma^\star}(p_0)=T_d-m$, where $m>0$ exceeds the expected initial
uncertainty, places $e_0$ on the early side, so that by \eqref{eq:e_interval}
the robot never arrives late, at the price of arriving up to $|e_0|$ seconds
early if the correction has not been completed.
\end{remark}

\begin{remark}[Prescribed times below the straight-line
bound]\label{rem:infeasible}
If $T_d<\|p_0-p_d\|/s^*$, no field can satisfy $\eta_\sigma(p_0)=T_d$, but the
closed loop remains well posed: the mission starts late ($e_0>0$), the robot
recovers time at the rate allowed by $\Gamma$, and it arrives late, with
$t_a-T_d\ge\|p_0-p_d\|/s^*-T_d>0$. This deficit is a lower bound on the timing
error of \emph{any} guidance law for a robot that travels at the constant speed
$s^*$.
\end{remark}

\begin{figure}[!t]
    \centering
    \includegraphics[width=\columnwidth]{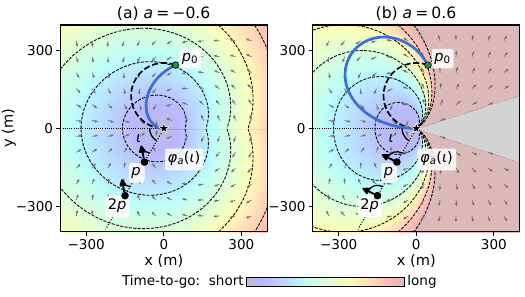}
    \caption{Two members of the rotated family of
    Definition~\ref{def:rot_family} over the circular arc flow,
    $\varphi_b(\iota)=\iota$, with $\iota_c=1$, $\delta_\phi=0.15$ and
    $s^*=16$~m/s: (a)\label{fig:familia_a} $a=-0.6$, tilted towards the target,
    $\eta_a(p_0)=20.5$\,s, and (b)\label{fig:familia_b} $a=0.6$, tilted away
    from it, $\eta_a(p_0)=51.6$\,s. The heat map is the time-to-go $\eta_a$
    on a common scale, the dashed lines are its isochrones every $10$\,s, and
    the gray arrows are $\hat f_a$. From the same $p_0$ (green dot), the
    streamline of $\hat f_a$ (blue) is shorter or longer than that of the base
    field (black dashed, $\eta_b(p_0)=27.7$\,s), yet both reach $p_d$
    (star) along $\hat v^*=[1,0]^\top$, because the tilt vanishes on the arrival
    ray (dotted). Lower half: bearing $\iota$ and flow angle
    $\varphi_a(\iota)$, which take the same values at $p$ and $2p$, where
    $\eta_a(2p)=2\eta_a(p)$. Gray in (b): the sector $|\iota|\ge\bar\iota$,
    outside the domain of the member.}
    \label{fig:familia}
\end{figure}

Theorem~\ref{thm:assign} turns a prescribed arrival time into a geometric
requirement: a family of fields whose time-to-go at $p_0$ varies continuously
and monotonically with a single parameter. We build it from a base field that
already reaches $p_d$ tangentially to $\hat v^*$, by tilting its direction at
each point by an angle controlled by one scalar. Tilting the flow away from the
target lengthens its streamlines and delays the arrival, and tilting it towards
the target advances it (Fig.~\ref{fig:familia}), while a tilt that vanishes on
the arrival ray preserves the final orientation. The tilt is applied once,
before the flight, and decides which field is flown, whereas the regulation
angle $\zeta$ acts in flight on that field, only when a timing error appears.
To keep every quantity explicit, we work with scale-invariant fields, whose
direction depends only on the bearing of the robot as seen from the target: the
whole design becomes one-dimensional, and the time-to-go follows from a function
of a single angle that is computed once in advance.

\subsection{Scale-invariant fields}\label{subsec:scale}
\begin{definition}[Scale-invariant GVF]\label{def:scale_inv}
Let $r:=\|p\|$ and let $\iota\in\mathbb R$ be the polar angle of $p$ measured
from the arrival ray and \emph{unwrapped} along the trajectory, so that
$(r,\iota)$ are coordinates on the covering space of $
\mathbb R^2\setminus\{p_d\}$. A GVF is \emph{scale invariant} if $\hat f(\alpha p)=
\hat f(p)$ for all $\alpha>0$ at the same $\iota$, in which case there is an odd
function $\varphi_0$ on an interval of $\mathbb R$, which is called the
\emph{flow angle}, with $0<\varphi_0(\iota)<\pi$ for $\iota>\iota_d$, such that
$\varphi_0(\iota)$ is the angle from the inward radial direction $-\hat e_r$ to
$\hat f$, and $\angle\hat f=-(\iota+\varphi_0(\iota))$.
\end{definition}

The kinematics of a vehicle flying at $s^*$ along $\chi^*$ are
\begin{equation}\label{eq:polar}
    \dot r=-s^*\cos\varphi,\qquad r
    \dot \iota=-s^*\sin\varphi,\qquad\varphi:=\varphi_0(\iota)-\zeta,
\end{equation}
so along the flow $|\iota-\iota_d|$ decreases strictly, and $r$ decreases if and
only if $|\varphi_0|<\pi/2$. We write $\iota_d$ for the final angle,
$\iota\to\iota_d$ as the flow reaches $p_d$. If $\iota_d$ is finite and
$\varphi_0(\iota_d)=0$, every streamline thus reaches $p_d$ with
$\angle\hat f=-(\iota+\varphi_0(\iota))\to-\iota_d$, i.e., tangentially to a
common direction $\hat v^*$; if the turn is infinite, $\iota_d=-\infty$, the
heading has no limit in general. All the spatiotemporal behaviour of the robot
follows from the flow angle $\varphi_0(\iota)$:

\begin{lemma}[Closed forms]\label{lem:scale_forms}
Let $\hat f$ be scale invariant with $\varphi_0\in\mathcal C^1$, $\varphi_0>0$,
and let $\xi:=s^*\eta/r-1$. Then $\xi$ solves
\begin{equation}\label{eq:D_ode}
    \sin\varphi_0\,\xi'+\cos\varphi_0\,\xi=1-\cos\varphi_0 ,
\end{equation}
selected by finiteness of $\eta$ (with $\xi(\iota_d)=0$ when $\iota_d$ is finite
and $\varphi_0(\iota_d)=0$), and with $s=s^*$,
\begin{align}
    \eta(p)&=\frac{r}{s^*}\big(1+\xi(\iota)\big), \label{eq:eta_gen}\\
    L_\parallel\eta&=-1,\qquad
    L_\perp\eta(\iota)=\frac{\cos\varphi_0-1-\xi}{\sin\varphi_0},
    \label{eq:B_gen}\\
    2|L_\perp\eta|\cot\frac{\varphi_0}{2}&=2+\frac{\xi}{\sin^2(\varphi_0/2)}>2 .
    \label{eq:G_gen}
\end{align}
Here $\varphi_0$ is extended as an odd function and $\xi$ as an even one, so
that \eqref{eq:B_gen} is odd in $\iota$. In particular, $\xi>0$ and
$L_\perp\eta<0$ strictly for $\iota>\iota_d$: a non-degenerate scale-invariant
field is time-regulating at every point off the arrival ray, and its neutral set
reduces to the arrival ray. Assume in addition that $\iota_d=0$ and that
$\varphi_0$ is odd and $\mathcal C^3$ with $\alpha_0:=\varphi_0'(0)>0$. Then
$\xi(\iota)=\tfrac{\alpha_0^2}{2(2\alpha_0+1)}\iota^2+\mathcal O(\iota^4)$ and
$L_\perp\eta(\iota)=-\tfrac{\alpha_0(\alpha_0+1)}{2\alpha_0+1}\iota+
\mathcal O(\iota^3)$.
\end{lemma}
\begin{proof}
See Appendix~\ref{app:lemma3}.
\end{proof}

Lemma~\ref{lem:scale_forms} also predicts the transient of a robot with a
nonzero timing error. For an early robot, inequality \eqref{eq:G_gen}, which
only uses $\xi>0$, keeps the robot from turning past the flow while it delays;
for a late robot, the margin $\vartheta$ built into $\Gamma$ keeps the
regulation angle below a fixed value. The following lemma turns both facts into
a bound on the bearing that holds during the whole mission.

\begin{lemma}[Angular confinement]\label{lem:confine}
Let $\hat f$ be scale invariant with $\iota_d=0$ and let $p(\cdot)$ be the
solution of the closed loop \eqref{eq:closed_loop}. Then
$\operatorname{sgn}\zeta=\operatorname{sgn}(e)\operatorname{sgn}(\iota)$
whenever $\zeta\neq0$, and:
\begin{enumerate}
    \item if $e_0\le0$, then $|\zeta|<\pi-|\varphi_0|$ and $|\iota(t)|$ is
    non-increasing, so $|\iota(t)|\le|\iota_0|$;
    \item if $e_0>0$, then
    $|\zeta|<\alpha_\vartheta:=\arcsin\sqrt\vartheta<\pi/2$ and
    $|\iota(t)|\le\max(|\iota_0|,\iota_\vartheta)$, where
    $\iota_\vartheta:=\sup\{v:\varphi_0(v)\le\alpha_\vartheta\}$.
\end{enumerate}
In both cases the trajectory stays in the sector
$|\iota|\le\max(|\iota_0|,\iota_\vartheta)$, and
hence away from the boundary of $\Omega$ provided this sector lies in the domain
of $\varphi_0$.\end{lemma}

\begin{IEEEproof}
   See Appendix~\ref{app:lemma4}.
\end{IEEEproof}

\subsection{Building a rotated family}\label{subsec:rot_family}

Let $\hat f_b$ be a scale-invariant field satisfying the hypotheses of
Lemma~\ref{lem:scale_forms}, with an odd flow angle $\varphi_b\in\mathcal C^3$,
$\varphi_b(0)=0$ and
$\alpha_b:=\varphi_b'(0)>0$, which we call the \emph{base field}. Fix
$\iota_c>0$ and
$\delta_\phi\in(0,\pi)$ small enough such that
$\varphi_b\le\bar\varphi:=\pi-\delta_\phi$ on
$(0,|\iota_0|]$, and let $H(\iota):=\iota^3/(\iota^2+\iota_c^2)^{3/2}$.

\begin{definition}[Rotated family]\label{def:rot_family}
The \emph{rotated family} over $\hat f_b$ is the family $\{
\hat f_a\}_{a\in[-1,1]}$ of
scale-invariant fields whose flow angles are
\begin{equation}\label{eq:phi0_family}
    \varphi_a(\iota):=\begin{cases}
    \varphi_b(\iota)+a\big[\bar\varphi\,H(\iota)-\varphi_b(\iota)H(\iota)^2\big],
    & a\ge0,\\[2pt]
    \varphi_b(\iota)\big(1+a\,\iota^2/(\iota^2+\iota_c^2)\big), &
    a<0.\end{cases}
\end{equation}
\end{definition}

Each member is defined on the sector $|\iota|<\bar\iota$, where
$\bar\iota:=\sup\{v>0:\varphi_a<\pi\text{ on }(0,v)\}$ depends on the parameters
(grey sector
in Fig.~\ref{fig:familia_b}). The parameter $a$ sets how much the base field is
tilted. For $a=0$
the base field is recovered, for $a>0$ the flow angle increases, tilting the
flow away from the
target (Fig.~\ref{fig:familia_b}), and for $a<0$ it decreases, tilting the flow
towards it
(Fig.~\ref{fig:familia_a}). Near the arrival ray the tilt is $
\mathcal O(\iota^3)$, so every member has the final
angle and the final direction of $\hat f_b$.

The parameter $a$ sweeps the arrival times continuously because the travel time
is monotone in the flow angle.

\begin{lemma}[Monotone arrival functional]\label{lem:J}
Let $r_0>0$ and $\iota_0>0$. Call $\varphi:(0,\iota_0]\to(0,\pi)$
\emph{admissible} if it is continuous and $\alpha_-v\le\varphi(v)\le\alpha_+v$
near $v=0$ for some $0<\alpha_-\le\alpha_+$, and define
\begin{equation}\label{eq:J_def}
    r_\varphi(v):=r_0e^{-\int_v^{\iota_0}\cot\varphi},\qquad
    J[\varphi]:=\int_0^{\iota_0}\frac{r_\varphi(v)}{s^*\sin\varphi(v)}\,dv .
\end{equation}
Then $J[\varphi]<\infty$, $r_\varphi(v)\to0$ as $v\to0$,
$J[\varphi_0]=\eta(p_0)$ for the flow angle of the field, and
$\varphi_1\le\varphi_2$ implies $J[\varphi_1]\le J[\varphi_2]$. The inequality
is strict if $\varphi_1<\varphi_2$ on a set of positive measure. Moreover, if
the admissible functions $\varphi_n$ and $\varphi$ satisfy
$\varphi_-\le\varphi_n\le\varphi_+$ for two admissible functions $\varphi_\pm$
and $\varphi_n\to\varphi$ pointwise, then $J[\varphi_n]\to J[\varphi]$.
\end{lemma}

\begin{IEEEproof}
See Appendix~\ref{app:lemma6}.
\end{IEEEproof}

The next lemma shows that each member is an admissible scale-invariant field
with the final direction of the base field, that its time-to-go at $p_0$ is
continuous and strictly monotone in $a$, and that these times cover every
feasible arrival time; it also bounds the flow angle from below, which controls
the turn rate.

\begin{lemma}[The family fits the framework]\label{lem:rot_fits}
For every $(a,\iota_c,\delta_\phi)$, $\varphi_a$ in \eqref{eq:phi0_family} is
odd, $\mathcal C^1$, $\varphi_a(0)=0$, $\varphi_a'(0)=\alpha_b$ and
$0<\varphi_a<\pi$ on $(0,\bar\iota)$, so each member is an admissible
scale-invariant GVF with the finite turn and the final direction of $\hat f_b$.
Moreover, for every $p_0$ off the arrival ray and $\iota_0:=\iota(p_0)$:
\begin{enumerate}
    \item if $|\iota_0|<\bar\iota$, then
    $\alpha_-:=\inf_{0<\iota\le|\iota_0|}\varphi_a(\iota)/\iota>0$, and
    $\varphi_a\ge\varphi_b$ on $(0,|\iota_0|]$ for $a\ge0$, so
    $\alpha_-\ge\inf_{0<\iota\le|\iota_0|}\varphi_b(\iota)/\iota$;
    \item $a\mapsto\eta_a(p_0)$ is continuous and strictly increasing on the
    interval of parameters $a$ for which $|\iota_0|<\bar\iota$, so the family
    restricted to this interval is assignment-capable at $p_0$;
    \item its range satisfies $\bigcup_{\iota_c,\delta_\phi}
    \mathcal T(p_0)\supseteq(\|p_0\|/s^*,\infty)$.
\end{enumerate}
\end{lemma}

\begin{IEEEproof}
See Appendix~\ref{app:lemma7}.
\end{IEEEproof}

We can now return to Problem~\ref{prob:ideal_guidance} with the rotated family
as the family of Theorem~\ref{thm:assign}.

\begin{theorem}[Time assignment by rotation]\label{thm:rot_any}
Let $s\equiv s^*$, let $\hat f_b$ be a base field with $\iota(p_0)\neq0$, and
let
$T_d>\|p_0-p_d\|/s^*$. Then there are parameters $(a,\iota_c,\delta_\phi)$ with
$|\iota(p_0)|<\bar\iota$ such that the member $\hat f_a$ of the rotated family
satisfies
$\eta_a(p_0)=T_d$. Let $\chi^*$ be the reference \eqref{eq:chi_star} built on
$\hat f_a$. Then the
solution of the closed loop \eqref{eq:closed_loop} satisfies
\begin{enumerate}
    \item $e\equiv0$, $\zeta\equiv0$ and $\chi^*(p(t),t)\equiv\hat f_a(p(t))$,
    so the robot follows
    the streamline of $\hat f_a$ through $p_0$;
    \item $p(t)\to p_d$ as $t\to t_a$, with $t_a=T_d$;
    \item $|\iota(t)|$ is non-increasing and $\chi^*(p(t),t)\to\hat v^*$ as
    $t\to t_a$;
    \item if $a\ge0$ and $\alpha_b\ge1$, the reference heading
    $\theta_{\chi^*}(t):=\angle\chi^*(p(t),t)$ has a bounded rate,
    $\sup_{[0,t_a)}|\dot\theta_{\chi^*}|<\infty$.
\end{enumerate}
Consequently $u=\chi^*$ solves Problem~\ref{prob:ideal_guidance}.
\end{theorem}
\begin{IEEEproof}
Existence of the parameters is item~3 of Lemma~\ref{lem:rot_fits}, where the
constructions use
$\iota_c$ and $\delta_\phi$ for which $|\iota(p_0)|<\bar\iota$.
Theorem~\ref{thm:assign}, applied
to the rotated family, gives item~1 and $t_a=T_d$, and since the drone flies a
streamline of the
admissible field $\hat f_a$, it reaches $p_d$, which is item~2. Since
$\zeta\equiv0$,
\eqref{eq:polar} gives $\varphi=\varphi_a>0$, so $|\iota|$ decreases strictly
and reaches $0$ in the
finite time $\eta_a(p_0)$ (Lemma~\ref{lem:J}), and $\varphi_a(0)=0$ gives
$\chi^*=\hat f_a\to\hat v^*$ (Section~\ref{subsec:scale}), which is item~3. For
item~4,
$\dot\theta_{\chi^*}=-(1+\varphi_a'(|\iota|))\dot \iota$ with $|
\dot \iota|=s^*\sin\varphi_a/r$, so it suffices to bound $|\iota|/r$ and, since
$\varphi_a'$ is continuous and $|\iota|$ is non-increasing, to do so on the last
segment $\{|\iota|\le \iota_\pi\}$, where
$\iota_\pi:=\sup\{v:\varphi_a(v)\le\pi/2\}>0$; on its complement $r$ is bounded
below, because $r$ is continuous and positive on the compact time interval spent
there, and the whole expression is continuous. On the last segment
$\tan\varphi_a>0$, and since $\varphi_b$ is odd and $\mathcal C^3$,
$\varphi_b(\iota)=\alpha_b\iota+\mathcal O(\iota^3)$; with item~1 of
Lemma~\ref{lem:rot_fits} this gives, for $a\ge0$ and $\alpha_b\ge1$, some $C>0$
and $|\iota|$ small,
$\tan\varphi_a/|\iota|\ge\varphi_b(|\iota|)/|\iota|\ge1-C\iota^2$. Take
$\iota_1$ with
$C\iota_1^2\le\tfrac12$ and let $r_1$ be the radius at which $|\iota|=\iota_1$.
Dividing the
identities in \eqref{eq:polar}, $d\ln|\iota|/d\ln
r=\tan\varphi_a/|\iota|\ge\tfrac12$, so
$|\iota|\le\iota_1(r/r_1)^{1/2}$ for $r\le r_1$; then
$d\ln(|\iota|/r)=(\tan\varphi_a/|\iota|-1)\,d\ln r$ gives, as $r$ decreases,
$\ln\frac{|\iota|/r}{\iota_1/r_1}\le\int_r^{r_1}C\iota^2\,\frac{dr'}{r'}\le
C\iota_1^2$, so $|\iota|/r\le(\iota_1/r_1)e^{C\iota_1^2}$ is bounded up to
arrival.

Finally, arrival and timing are item~2, and under \eqref{eq:uv} $\hat
v=\chi^*\to\hat v^*$ by item~3, so $u=\chi^*$ solves
Problem~\ref{prob:ideal_guidance}.
\end{IEEEproof}

Theorem~\ref{thm:rot_any} thus covers every feasible time from any $p_0$ off
the arrival ray. The bound itself would require the straight segment, which off
the ray arrives with a different heading; times below it are infeasible
(Remark~\ref{rem:infeasible}); and from the arrival ray, every member of the
family flies the same straight path.

\subsection{Examples of base fields}\label{subsec:examples}

\begin{figure}[!t]
    \centering
    \includegraphics[width=\columnwidth]{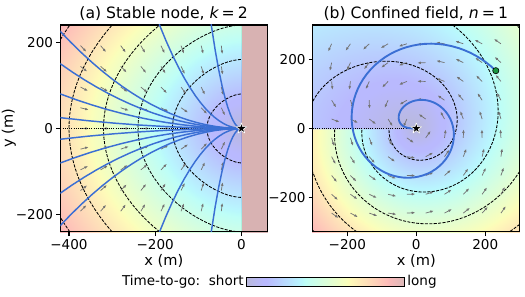}
    \caption{Two base fields. The heat map is the time-to-go $\eta$, the dashed
    lines are its isochrones, the gray arrows are $\hat f$, the blue lines are
    streamlines, the star is $p_d$ and the dotted line is the arrival ray.
    (a)~Stable node, defined on $x<0$. (b)~Confined field
    \eqref{eq:phi0_stack} with $\gamma=1.4$ and $\iota_{\mathrm{cap}}=0.6$, on
    the sheet of the last turn: the streamline from the green dot winds around
    $p_d$ inside the initial disc and captures the arrival ray tangentially.}
    \label{fig:bases}
\end{figure}

Figs.~\ref{fig:isocronas}(b) and~\ref{fig:bases} show the base fields of this
section, and Fig.~\ref{fig:misiones} the members assigned to them in
Section~\ref{subsec:sim_assign}.

The \emph{circular arc flow} of \cite{he2025novel} (Fig.~\ref{fig:isocronas}(b)),
$\hat f(p)=[x^2-y^2,\,2xy]^\top/\|p\|^2$, has the flow angle
$\varphi_b(\iota)=\iota$ on $(-\pi,\pi)$ with $\iota_d=0$. Its streamlines are
circular arcs through $p_d$ tangent to a common axis, with
$\xi(\iota)=\iota/\sin\iota-1$ in closed form and $\alpha_b=1$, so
Theorem~\ref{thm:rot_any} applies with bounded turn rate. Its domain excludes
the positive $x$-axis, and its neutral set is the arrival ray, the negative
$x$-axis. Near that ray the family still reaches larger times, but only with
$\iota_c\lesssim|\iota_0|$, i.e., with a turn rate that grows without bound as
$\iota_0\to0$; for any fixed turn-rate budget there is therefore a neighbourhood
of the arrival ray from which the time cannot be regulated.

The \emph{stable node} $\dot x=-\mu x$, $\dot y=-k\mu y$ on $\{x<0\}$
(Fig.~\ref{fig:bases}(a)) is scale invariant with
\begin{equation}\label{eq:phi0_node}
    \varphi_b(\iota)=\arctan\frac{(k-1)\sin2\iota}{(k+1)-(k-1)\cos2\iota},
\end{equation}
$\alpha_b=k-1$ and a flow angle bounded by $\arctan\frac{k-1}{2\sqrt k}$
($\alpha_b=1$ and about $19.5^\circ$ for $k=2$). Its streamlines are the curves $y=c|x|^k$,
$c\in\mathbb R$, which for $k>1$ reach $p_d$ tangentially to the $x$-axis, and
its time-to-go is their arc length divided by $s^*$, which for $k=2$ is
\begin{equation}\label{eq:eta_node}
    \eta(p)=\frac1{s^*}\Big(\tfrac12\sqrt{x^2+4y^2}+\frac{x^2}{4|y|}\operatorname{asinh}\frac{2|y|}{|x|}\Big),
    \qquad y\neq0,
\end{equation}
and $\eta(p)=|x|/s^*$ on the $x$-axis. For $k=2$, where $\alpha_b=1$, the node
has the same timing sensitivity as the circular flow near the arrival ray
($L_\perp\eta\simeq-\tfrac23\iota$, Lemma~\ref{lem:scale_forms}) and the same
guarantees once rotated, so the construction does not rely on the circular
flow. Away from the arrival ray, the streamlines of the node are flatter and its
time-to-go is closer to the straight-line bound, but its domain is the
half-plane $x<0$, since for $x>0$ its streamlines reach $p_d$ with the opposite
heading; only the circular flow admits starts behind the target.

The \emph{logarithmic spiral}, $\varphi_b\equiv\gamma$, crosses every ray from
$p_d$ at the constant angle $\gamma$ and has the time-to-go
$\eta(p)=\|p-p_d\|/(s^*\cos\gamma)$, so it meets any prescribed time with
$\gamma=\arccos(\|p_0\|/(s^*T_d))$ and has no arrival-ray restriction. It is not
a base, however: $\varphi_b(0)\neq0$ and $\iota_d=-\infty$, so its streamlines
wind infinitely many times around $p_d$ without a common final direction. The
\emph{confined field} (Fig.~\ref{fig:bases}(b)) combines the spiral with a flow
whose angle is linear near the arrival ray. Fix $n\in\mathbb N$, put
$\iota_d:=-2\pi n$ and let
\begin{equation}\label{eq:phi0_stack}
    \varphi_0(\iota):=\gamma\,\tanh\!\Big(\frac{\iota-\iota_d}{\iota_{\mathrm{cap}}}\Big),\qquad
    \gamma\in(0,\tfrac\pi2),\ \iota_{\mathrm{cap}}>0 ,
\end{equation}
where $\iota$ is the unwrapped angle of Definition~\ref{def:scale_inv}, tracked
by the robot along its trajectory. The field is thus defined on the covering
space (Definition~\ref{def:adm_gvf}), and the same planar position has different
values of $\varphi_0$ and $\eta$ on different sheets. Away from $\iota_d$ it
behaves like a spiral with $r$ strictly decreasing, so the robot turns around
$p_d$ by the total angle $\iota_0+2\pi n$ (between $n-\tfrac12$ and
$n+\tfrac12$ turns) without leaving the disc of radius $\|p_0\|$. Within
$|\iota-\iota_d|\lesssim\iota_{\mathrm{cap}}$ it behaves like the circular flow
with $\alpha_0=\gamma/\iota_{\mathrm{cap}}$ and captures the arrival ray
tangentially.

After the shift $\tilde\iota:=\iota-\iota_d$, the confined field is therefore a
base with $\alpha_b=\gamma/\iota_{\mathrm{cap}}$, and the bounded turn rate of
Theorem~\ref{thm:rot_any} requires $\gamma\ge\iota_{\mathrm{cap}}$. It is also
assignment-capable in $\gamma$ itself: $\varphi_0$ is pointwise increasing in
$\gamma$, so $\eta_\gamma(p_0)=J[\varphi_0(\cdot\,;\gamma)]$ is continuous and
strictly increasing by Lemma~\ref{lem:J}, from $\|p_0\|/s^*$ as $\gamma\to0$ to
$J[\varphi_0(\cdot\,;\pi/2)]$, which grows without bound with $n$. Choosing
first $n$ and then $\gamma$, it attains any $T_d>\|p_0\|/s^*$ inside a bounded
airspace, as in a holding stack before a landing slot. It buys time with turns
rather than with distance: along any trajectory with $r$ strictly decreasing,
\eqref{eq:polar} gives
$t_a=\int_0^{r_0}dr/(s^*\cos\varphi)\le(r_0/s^*)\sec\varphi_{\max}$, with
$r_0:=\|p_0-p_d\|$ and $\varphi_{\max}<\pi/2$ the largest flow angle met, so a
large delay requires flying nearly around $p_d$, unless $r$ is allowed to grow,
as in the rotated family with $a>0$. Its design constraint is the radius at
which the capture begins,
\begin{equation}\label{eq:r_capture}
    r_c=r_0\exp\Big(-\int_{\iota_{\mathrm{cap}}}^{\iota_0-\iota_d}\cot\varphi_0\Big)\approx
    r_0\,e^{-(\iota_0-\iota_d-\iota_{\mathrm{cap}})\cot\gamma},
\end{equation}
which must remain well above the turn radius $s^*/\omega_{\max}$ of a vehicle
with turn-rate limit $\omega_{\max}$. For modest delays, $\gamma$ is small,
$r_c$ collapses and the capture cannot be completed.

\begin{remark}[Role of scale invariance]\label{rem:generic_limits}
Scale invariance is what makes the construction explicit. By
Lemma~\ref{lem:scale_forms}, the neutral set of a scale-invariant field is its
arrival ray, the rotation of Definition~\ref{def:rot_family} acts on the scalar
flow angle and vanishes there by construction, and Lemma~\ref{lem:rot_fits}
gives the range of arrival times that the family attains. Rotating an arbitrary
admissible GVF pointwise, by prescribing its decay rate, meets two difficulties
instead. The rotation must vanish on the neutral set, where the two roots of
\eqref{eq:steer} are symmetric about the flow, and near $p_d$, to preserve the
final orientation, so the delay can only be generated elsewhere, with no control
of how much delay that region can hold. We do not claim that these difficulties
affect every construction without scale invariance.
\end{remark}

\section{Non-holonomic vehicles}\label{sec:unicycle}

So far, the guidance law has been designed under instantaneous heading
alignment. We now extend it to the unicycle model \eqref{eq:utheta}, as in
\cite{zhou2025inversekinematicsguidingvector}, by closing the loop with
\begin{equation}\label{eq:omega_control}
    \omega=-k_\omega\sin(\theta-\theta_{\chi^*})+\dot\theta_{\chi^*},\qquad
    k_\omega>0 ,
\end{equation}
where $\theta_{\chi^*}:=\angle\chi^*(p,t)$.

\begin{lemma}[Exponential heading tracking]\label{lem:heading}
Let $\tilde\theta:=\theta-\theta_{\chi^*}$. Under \eqref{eq:utheta} and
\eqref{eq:omega_control}, $\dot{\tilde\theta}=-k_\omega\sin\tilde\theta$ almost
everywhere, hence for $\tilde\theta(0)\in(-\pi,\pi)$
\begin{equation}\label{eq:tan_half}
    \tan\tfrac{\tilde\theta(t)}{2}=\tan\tfrac{\tilde\theta(0)}{2}e^{-k_\omega
    t},\qquad
    |\tilde\theta(t)|\le C_0e^{-k_\omega t},
\end{equation}
with $C_0:=2\tan(|\tilde\theta(0)|/2)$; in particular $\tilde\theta\equiv0$ if
$\tilde\theta(0)=0$.
\end{lemma}
\begin{IEEEproof}
Subtracting $\dot\theta_{\chi^*}$ gives the autonomous equation; separating
variables and using $\int\csc x\,dx=\ln|\tan(x/2)|$ gives \eqref{eq:tan_half},
and $\tan(x/2)\ge x/2$ on $[0,\pi)$ gives the envelope.
\end{IEEEproof}

Lemma~\ref{lem:heading} holds for every initial heading that is not opposite to
the reference, $\tilde\theta(0)\in(-\pi,\pi)$. We say that the initial heading
is \emph{aligned} in the particular case $\tilde\theta(0)=0$, i.e.,
$\theta(0)=\theta_{\chi^*}(p_0,0)$, in which the robot starts with its velocity
along the reference direction. The next theorem quantifies the timing effect of
the heading-tracking error in the general case, and shows that this effect
vanishes in the aligned one.

\begin{theorem}[Closed loop under unicycle kinematics]\label{thm:unicycle}
Let $s\equiv s^*$, $\tilde\theta(0)\in(-\pi,\pi)$,
$\bar\rho:=\sup\sqrt{1+(L_\perp\eta)^2}$ along the trajectory,
$\bar\nu:=\max(\nu_{\max},\sqrt{\bar\rho^2-1+b^2})$ and
$c_1:=(1+\bar\nu)C_0^2/4+\bar\rho C_0$. Let $\bar e$ be the solution of
$\dot{\bar e}=\lambda(p(t))\nu(\bar e)$ along the actual trajectory with $
\bar e(0)=e(0)$. Then:
\begin{enumerate}
    \item $|\tilde\theta(t)|\le C_0e^{-k_\omega t}$ and $|e(t)-\bar e(t)|\le
    c_1/k_\omega$ along the trajectory;
    \item if the initial heading is aligned, then $C_0=c_1=0$. Hence
    $\tilde\theta\equiv0$ and $e\equiv\bar e$, and all conclusions of
    Theorems~\ref{thm:assign} and~\ref{thm:rot_any} hold.
\end{enumerate}
\end{theorem}
\begin{IEEEproof}
The bound on $\tilde\theta$ is Lemma~\ref{lem:heading}. For the bound on $e$,
write $\hat v=\cos\tilde\theta\,\chi^*+\sin\tilde\theta\,E\chi^*$; since
$s^*\nabla\eta^\top\chi^*=-1+\lambda\nu$,
\begin{equation}\label{eq:edot_uni}
    \dot e=\lambda\nu+\Delta,\quad
    \Delta:=(1-\lambda\nu)(1-\cos\tilde\theta)+L_{s^*E\chi^*}\eta\,\sin\tilde\theta,
\end{equation}
where $|L_{s^*E\chi^*}\eta|\le s^*\|\nabla\eta\|\le\bar\rho$ by Cauchy--Schwarz
and $|\nu|\le\bar\nu$. Hence $|\Delta|\le\frac{1+\bar\nu}{2}C_0^2e^{-2k_\omega
t}+\bar\rho C_0e^{-k_\omega t}$, whose integral is at most $c_1/k_\omega$. As
$\nu$ is non-increasing in $e$, $D^+|e-\bar e|\le|\Delta|$, which integrates to
the bound since $\bar e(0)=e(0)$. For item~2, $\tilde\theta(0)=0$ gives
$C_0=c_1=0$, and the closed loop then coincides with the ideal one.
\end{IEEEproof}

\begin{remark}[Turn-rate limits]\label{rem:turn_limits}
The analysis of this paper imposes no bound on $\omega$, and the controller
\eqref{eq:omega_control} has no saturation. Note that the bounded turn rate of
Theorem~\ref{thm:rot_any} is a finite supremum that depends on the mission, not
a prescribed limit. Moreover, the bound $c_1/k_\omega$ of
Theorem~\ref{thm:unicycle} cannot be reduced arbitrarily on a real aircraft.
Indeed, the feedback term of \eqref{eq:omega_control} has magnitude
$k_\omega|\sin\tilde\theta(0)|$ at $t=0$, so a larger $k_\omega$ demands a
larger turn rate when the initial heading is misaligned. Lemma~\ref{lem:heading}
and Theorem~\ref{thm:unicycle} therefore hold as long as the command remains
within the turn-rate limit of the vehicle, which must be checked for each
mission.
\end{remark}

The controller \eqref{eq:omega_control} needs the rate $\dot\theta_{\chi^*}$ of
the reference heading as a feedforward term. For a scale-invariant field,
$\theta_{\chi^*}=-(\iota+\varphi_0(\iota))+\zeta$ modulo $2\pi$, so
\begin{equation}\label{eq:ff}
    \dot\theta_{\chi^*}=-\big(1+\varphi_0'(\iota)\big)
    \dot \iota+\dot\zeta,\qquad
    \dot \iota=\frac{y\dot x-x\dot y}{\|p\|^2},
\end{equation}
evaluated with the measured velocity, where $\dot\zeta$ follows from the chain
rule applied to the expression of $\zeta$ in item~3 of Lemma~\ref{lem:zeta}.
This feedforward is exact and requires no second derivative of $\eta$: by scale
invariance, $L_\perp\eta$ and its derivative are functions of the scalar $\iota$
and of the speed, given by \eqref{eq:B_gen} and \eqref{eq:D_ode}, and $\eta$
itself enters only through $e$. If $\varphi_0$ is odd and $\mathcal C^3$ with
$\varphi_0'(0)>0$, it is also continuous up to arrival: the denominators of
$\dot\zeta$ are bounded away from zero by Lemma~\ref{lem:zeta}
($(L_\perp\eta)^2+b^2\ge b^2$, $Q\ge1-\vartheta$ and $\Gamma>0$), and the
expansions of Lemma~\ref{lem:scale_forms} extend $L_\perp\eta$ and its
derivative continuously across the arrival ray, where $\sin\varphi_0$ vanishes.

\section{Extension to multi-robot environments}\label{sec:multi}

We now extend the method to teams of robots. In this section $T_d$ is not
given: it is replaced by the value $T^\star$ that the robots agree on, and the
reactive law involves only differences of times-to-go.

Consider $N$ robots with initial positions $p_{0,i}$ and targets $p_{d,i}$,
$i=1,\dots,N$. Robot $i$ is governed by \eqref{eq:generic_dyn} with its own
speed $s_i$ and nominal speed $s_i^*$, which may differ from robot to robot.
Each robot tracks an
admissible GVF with arc length $\ell_i$ and time-to-go $\eta_i:=\ell_i/s_i^*$,
possibly from a different family and towards a different
target, and each $p_{0,i}$ lies off the arrival ray of its own base field. The
results of Sections~\ref{sec:toolbox}--\ref{sec:unicycle} concern a single
robot. Therefore, they apply to robot $i$ with $s$ and $s^*$ replaced by $s_i$
and $s_i^*$, and robot $i$ flies at its nominal speed when $s_i\equiv s_i^*$.
The robots
exchange
scalars over an undirected connected graph with weights $w_{ij}=w_{ji}\ge0$,
Laplacian
$\mathcal L$, diameter $\mathrm{diam}$ and algebraic connectivity
$\mu_2:=\mu_2(\mathcal L)>0$.
The goal is \emph{simultaneous arrival}, $t_{a,i}=t_{a,j}$ for all $i,j$, at a
time that the
robots choose themselves.

The structural fact behind this section is Lemma~\ref{lem:neutral}. Along its
own flow, each time-to-go decreases at one second per second, regardless of the
field. Let each drone follow the closed loop \eqref{eq:closed_loop} built on its
own field, $\dot p_i=s_i^*\chi_i^*(p_i,t)$. By construction of the regulation
angle (Lemma~\ref{lem:zeta}),
$\dot\eta_i=L_{s_i^*\chi_i^*}\eta_i=L_\parallel\eta_i+\lambda_i\nu_i$. Since
Lemma~\ref{lem:neutral} gives $L_\parallel\eta_i=-1$, we obtain
\begin{equation}\label{eq:eta_multi}
    \dot\eta_i=-1+\lambda_i\,\nu_i ,\qquad i=1,\dots,N.
\end{equation}
The differences $\eta_i-\eta_j$ are therefore driven \emph{only} by the
regulation terms, and nominal flight does not create disagreement. This makes
two complementary mechanisms available, one that plans and one that reacts.

\subsection{Planning: agreeing on a common arrival time}
Before starting, each robot evaluates the time-to-go $T_i:=\eta_{b,i}(p_{0,i})$
of its unrotated base field,
which is feasible for it by construction. The drones then run the
max-consensus
\begin{equation}\label{eq:max_consensus}
    \hat T_i\leftarrow\max\Big(\hat T_i,\ \max_{j:\,w_{ij}>0}
    \hat T_j\Big),\qquad \hat T_i=T_i\ \text{initially}.
\end{equation}

\begin{assumption}[Communication and timing]\label{ass:comm}
The robots share a common clock and exchange scalars with their neighbors
without delays or losses. The planning phase is completed before the mission
starts at $t=0$. In particular, the scalars $T_i$ are evaluated at the positions
$p_{0,i}$ from which the robots start the guidance at $t=0$, and the rounds of
\eqref{eq:max_consensus} are synchronous.
\end{assumption}

For instance, Assumption~\ref{ass:comm} holds when the robots wait at $p_{0,i}$
during the planning phase (as before take-off). Otherwise, the times-to-go would
change during the rounds, and the convergence of \eqref{eq:max_consensus} for
fixed scalars would not apply directly.

\begin{theorem}[Simultaneous arrival at a consensus-chosen time]\label{thm:sync}
Let Assumption~\ref{ass:comm} hold, let $s_i\equiv s_i^*$ for all $i$ and let
each robot use the rotated family of Definition~\ref{def:rot_family}
over its base field. Then:
\begin{enumerate}
    \item after $\mathrm{diam}$ rounds of \eqref{eq:max_consensus} every robot
    holds the same value
    $T^\star:=\max_iT_i$, which is feasible for each robot, i.e.,
    $T^\star>\|p_{0,i}-p_{d,i}\|/s_i^*$ for all $i$;
    \item each robot admits a member of its family with
    $\eta_{a_i}(p_{0,i})=T^\star$, and
    $a_i\ge0$ for all $i$, with $a_i=0$ for the robot that attains the maximum;
    \item under ideal actuation \eqref{eq:uv}, or under \eqref{eq:utheta} with
    the controller \eqref{eq:omega_control} and aligned initial headings,
    $\eta_i(p_i(t))=T^\star-t$ holds for all $i$ and all
    $t\in[0,T^\star)$ without any further communication. Every robot then
    arrives exactly at $T^\star$ with its own final
    orientation and, if moreover $\alpha_{b,i}\ge1$, with a
    turn rate that remains bounded up to arrival;
    \item under \eqref{eq:utheta} with the controller \eqref{eq:omega_control}
    and any initial headings with $\tilde\theta_i(0)\in(-\pi,\pi)$,
    $|\eta_i(p_i(t))-(T^\star-t)|\le c_{1,i}/k_\omega$ along the trajectory of each robot, where $c_{1,i}$ is the
    constant $c_1$ of Theorem~\ref{thm:unicycle} for robot $i$.
\end{enumerate}
\end{theorem}
\begin{IEEEproof}
Item~1: \eqref{eq:max_consensus} propagates the largest value by one hop per
round, so after
$\mathrm{diam}$ rounds it has reached all nodes, and no value larger than
$\max_iT_i$ is ever
created. Moreover, $T_i\ge\|p_{0,i}-p_{d,i}\|/s_i^*$ by \eqref{eq:ttg_def}, and
the inequality is strict off
the arrival ray. Item~2: by Theorem~\ref{thm:rot_any} each robot can choose
$(\iota_c,\delta_\phi)$ with $|\iota(p_{0,i})|<\bar\iota$ and
$\eta_{a=1}(p_{0,i})>T^\star$. For that choice,
$a\mapsto\eta_a(p_{0,i})$ is continuous and strictly increasing on $[0,1]$ by
item~2 of
Lemma~\ref{lem:rot_fits}, and $\eta_{a=0}(p_{0,i})=T_i\le T^\star$. Hence the
intermediate value
theorem gives a unique $a_i\in[0,1]$ with $\eta_{a_i}(p_{0,i})=T^\star$, and
$a_i=0$ where
$T_i=T^\star$. Item~3 is Theorem~\ref{thm:assign} applied to each robot,
together with
Theorem~\ref{thm:rot_any} for the final orientation and the turn rate, which
holds for $a_i\ge0$
and $\alpha_{b,i}\ge1$. Under \eqref{eq:utheta} with
aligned initial headings, item~2 of Theorem~\ref{thm:unicycle} gives the
same conclusions. Item~4 is item~1 of Theorem~\ref{thm:unicycle} with
$T_d=T^\star$. Indeed, the assignment of item~2 gives $e_i(0)=0$, so the
comparison solution is $\bar e_i\equiv0$.
\end{IEEEproof}

The max-consensus is a deliberate choice: the group waits for its slowest
member, which travels its own base field, while all the others only lengthen
their paths ($a_i\ge0$), which is the regime in which Theorem~\ref{thm:rot_any}
guarantees a bounded turn rate. An earlier common time can be obtained by
running \eqref{eq:max_consensus} on the straight-line bounds
$\|p_{0,i}-p_{d,i}\|/s_i^*$ plus a margin, but this may assign members with
$a_i<0$, for which the turn rate is no longer guaranteed to be bounded. In all
cases, the planning phase outputs fields, not trajectories, and each robot then
reacts to its own state without replanning.

\subsection{Reacting: consensus on the time-to-go}
Planning cannot anticipate inaccurate initial data or disagreements created
while traveling. The
reactive mechanism replaces each robot's timing error by its local disagreement,
so that the
disagreement between the robots' times-to-go decays while they retain timing
sensitivity.

Each robot then follows the closed loop \eqref{eq:closed_loop}, with $s_i\equiv
s_i^*$ and its timing
error replaced by its local disagreement
\begin{equation}\label{eq:e_multi}
    e_i:=\sum_{j}w_{ij}\,(\eta_i-\eta_j)=(\mathcal L\eta)_i ,
\end{equation}
which it evaluates from the times-to-go broadcast by its neighbors
(Assumption~\ref{ass:comm}). We measure the disagreement of the team by
\begin{equation}\label{eq:V_def}
    V:=\tfrac12\eta^\top
    \mathcal L\eta=\tfrac12\sum_{i<j}w_{ij}(\eta_i-\eta_j)^2,
\end{equation}
which vanishes if and only if $\eta_i=\eta_j$ for all $i,j$, since the graph is
connected. Each drone leaves the team when it arrives, so the analysis holds on
$[0,\underline t)$, where $\underline t:=\min_it_{a,i}$ is the first arrival
time.

\begin{proposition}[Reactive consensus on the time-to-go]\label{prop:consensus}
Along the closed loop with timing errors \eqref{eq:e_multi},
\begin{enumerate}
    \item $V$ is non-increasing on $[0,\underline t)$;
    \item $|\eta_i-\eta_j|\le2\sqrt{2V/\mu_2}$ for all $i,j$;
    \item if $\lambda_i(t)\ge\lambda_{\min}>0$ for all $i$ and all
    $t\in[t_1,t_2]\subset[0,\underline t)$, then
    \begin{equation}\label{eq:V_rate}
        V(t)\le V(t_1)\,e^{-2\lambda_{\min}k\mu_2(t-t_1)},\qquad
        t\in[t_1,t_2],
    \end{equation}
    where $k\in(0,\kappa/2]$ is the smallest secant slope of the rate function
    over the range of the local disagreements after $t_1$, given in
    Appendix~\ref{app:prop2}, and $k\to\kappa/2$ as $V(t_1)\to0$.
\end{enumerate}
\end{proposition}

\begin{IEEEproof}
    See Appendix~\ref{app:prop2}.
\end{IEEEproof}

The guaranteed decay rate of $V$ thus tends to $\kappa\lambda_{\min}\mu_2$, the
rate of the linearized consensus, as the disagreement vanishes. The agreement is
not reached in finite time, however: $|\nu(e)|\le\frac{\kappa}{2}|e|$ gives
$V(t)\ge V(0)e^{-\kappa\mu_Nt}$, with $\mu_N$ the largest eigenvalue of
$\mathcal L$, so the times-to-go coincide at the first arrival only if they
coincide initially, and otherwise they differ by at most
$2\sqrt{2V(\underline t)/\mu_2}$. For scale-invariant fields, the sector bound
of Lemma~\ref{lem:confine} also holds along \eqref{eq:e_multi}, since its proof
uses the sign of the error only pointwise in time, so each robot remains in the
sector $|\iota_i|\le\max(|\iota_{0,i}|,\iota_{\vartheta,i})$ of its field while
it corrects.

Proposition~\ref{prop:consensus} is stated under ideal actuation, where each
robot broadcasts only its time-to-go $\eta_j$. Under \eqref{eq:utheta}, the
feedforward \eqref{eq:ff} needs $\dot e_i=\sum_jw_{ij}(\dot\eta_i-\dot\eta_j)$,
so each robot also broadcasts its rate
$\dot\eta_j=s_j^*\nabla\eta_j^\top\hat v_j$ (otherwise $\dot e_i$ must be
estimated). The heading error of every robot whose initial
heading is aligned then remains zero, and the proposition holds by
Theorem~\ref{thm:unicycle}.

\begin{remark}[How the two mechanisms combine]\label{rem:consensus_limits}
Theorem~\ref{thm:sync} is the primary mechanism: in nominal conditions all
robots arrive at $T^\star$ after a finite number of scalar exchanges before
take-off and none in flight. Proposition~\ref{prop:consensus} is a reactive
safeguard: it reduces the disagreement while the robots retain timing
sensitivity, but it does not remove it in finite time, and it cannot create
timing sensitivity. If robot $i$ travels at $s_i\neq s_i^*$, then
$L_\parallel\eta_i=-s_i/s_i^*$, Lemma~\ref{lem:zeta} requires
$\nu_{\max}<2s_i/s_i^*$, and \eqref{eq:eta_multi} acquires the drift
$1-s_i/s_i^*$, which cannot be offset where
$\lambda_i\max(\nu_{\max},\Gamma)<|1-s_i/s_i^*|$. Since $\lambda_i\to0$ on each
neutral set, disagreements created near the arrival rays are not recovered. In
simulation, we have also observed that a zero-mean disturbance acting on one
robot is redistributed among its neighbors rather than canceled.
\end{remark}

\subsection{Arrival schedules and final headings}\label{subsec:schedule}
Simultaneous arrival is the simplest member of a larger class of missions. By
\eqref{eq:eta_multi}, in nominal flight each $\eta_i$ is a single integrator
with the common drift $-1$, which leaves every difference $\eta_i-\eta_j$
unchanged, as the relative positions in displacement-based formation control
\cite{oh2015survey}. Given offsets $\tau^*\in\mathbb R^N$, the robots can
therefore be required to arrive with $t_{a,i}-t_{a,j}=\tau_i^*-\tau_j^*$, e.g.,
one after another every $\Delta T$ with $\tau_i^*=(k_i-1)\Delta T$ for the
$k_i$-th robot of the landing order, while the robots still choose when the
schedule starts. Independently, each robot can be given its own final direction.
Turning a field rigidly about its target,
\begin{equation}\label{eq:field_turn}
    \hat f^{\beta}(p):=R(\beta)\,\hat f\big(R(-\beta)p\big),
\end{equation}
with $R(\beta)$ the rotation by $\beta$ and $p$ measured from $p_d$, maps
streamlines onto streamlines of the same length, so
$\eta^{\beta}(p)=\eta(R(-\beta)p)$, and shifts the final angle to
$\iota_d-\beta$, so the final heading turns by $\beta$.

\begin{corollary}[Scheduled arrival with individual final
headings]\label{cor:schedule}
Let Assumption~\ref{ass:comm} hold, $s_i\equiv s_i^*$ for all $i$,
$\tau^*\in\mathbb R^N$ and $\beta_i\in(-\pi,\pi]$, and let each robot use the
rotated family of Definition~\ref{def:rot_family} over its base field turned by
$\beta_i$ as in
\eqref{eq:field_turn}, with $p_{0,i}$ off its turned arrival ray. Then:
\begin{enumerate}
    \item after $\mathrm{diam}$ rounds of \eqref{eq:max_consensus} on
    $T_i:=\eta_{b,i}(p_{0,i})-\tau_i^*$
    every robot holds $T^\star:=\max_iT_i$, and robot $i$ admits a member with
    $\eta_{a_i}(p_{0,i})=T^\star+\tau_i^*$, $a_i\ge0$, with $a_i=0$ for the
    robot that attains the maximum;
    \item under the conditions of item~3 of Theorem~\ref{thm:sync} and without
    any further communication, every robot arrives at
    $t_{a,i}=T^\star+\tau_i^*$, with
    the final heading of its base field turned by $\beta_i$;
    \item Proposition~\ref{prop:consensus} holds with $\eta$ replaced by
    $\eta-\tau^*$, i.e., with
    \begin{equation}\label{eq:e_schedule}
        e_i:=\sum_jw_{ij}\big((\eta_i-\eta_j)-(\tau_i^*-\tau_j^*)\big)=\big(
        \mathcal L(\eta-\tau^*)\big)_i ,
    \end{equation}
    and if every robot that has arrived stays in the graph with
    $\eta_i:=t_{a,i}-t$, then
    $V=\tfrac12(\eta-\tau^*)^\top\mathcal L(\eta-\tau^*)$ is non-increasing up
    to the last arrival.
\end{enumerate}
\end{corollary}
\begin{IEEEproof}
The turned base is again scale invariant, with the same flow angle in the
shifted angle, so
Definition~\ref{def:rot_family} and Theorem~\ref{thm:rot_any} apply to it. Its
whole
rotated family is the turned image of the original one, with the same
times-to-go at corresponding
points. Items~1 and~2 then follow as in the proof of Theorem~\ref{thm:sync},
with
$\eta_{b,i}(p_{0,i})=T_i+\tau_i^*\le T^\star+\tau_i^*$ in place of $T_i\le
T^\star$, and with the
final heading turned by $\beta_i$. Item~3: $\tau^*$ is constant,
so $\eta-\tau^*$
obeys \eqref{eq:eta_multi}. The proof in Appendix~\ref{app:prop2} only uses
\eqref{eq:eta_multi}, the sign property $e\nu(e)<0$ and $\mathcal L\mathbf 1=0$.
A robot that has arrived obeys
\eqref{eq:eta_multi} with $\lambda_i=0$, so its term in $
\dot V=\sum_i\lambda_ie_i\nu(e_i)$
vanishes.
\end{IEEEproof}

Only the differences of the offsets matter: adding a constant to every
$\tau_i^*$ shifts $T^\star$ by the opposite amount and leaves every $t_{a,i}$
unchanged. The order of the schedule does matter for feasibility with bounded
turn rate, since every robot except the one that attains the maximum lengthens
its path, the more the later its slot; a robot that starts close to its arrival
ray, where all members have nearly the same time-to-go, should therefore be
placed early. Keeping the robots that have arrived in the graph, as exact
clocks, keeps it connected during a sequential arrival, but a robot that has
arrived no longer drifts, so any drift that the others accumulate afterwards is
no longer shared by the whole group (Section~\ref{subsec:sim_unicycle}).

\subsection{Separation between robots}\label{subsec:collision}
The mechanisms of this section coordinate times, not positions: each drone
follows its own field towards its own target, and nothing prevents two drones
from meeting where their streamlines cross. A common target even requires it,
since all the drones must be there at the same time. Separation is therefore a
matter of planning, and the tools of this section already provide it at the
arrival: the drones can be given individual targets that are a clearance apart,
arrival offsets $\tau_i^*$ that space them along a common final approach
(Corollary~\ref{cor:schedule}), or individual final headings $\beta_i$. En
route, the streamlines of different fields can still cross, and the assignment
of targets and members must account for it. A reactive safety filter on the
turn rate, e.g., the collision cone control barrier function of
\cite{collisionavoidance}, could handle the remaining encounters, at the price
of a detour that creates a timing error, which \eqref{eq:e_multi} shares with
the neighbors as any other disturbance. Combining the temporal layer with
separation guarantees is left for future work.

\section{Numerical Validations}\label{sec:simulations}

We evaluate the results of Sections~\ref{sec:toolbox}, ~\ref{sec:rotation}, and
~\ref{sec:multi} through numerical simulations of fixed-wing UAVs, first with a
single UAV flying different base fields, and then with teams of UAVs.

\subsection{Fixed-wing simulation setup}\label{subsec:sim_setup}

Each UAV is the unicycle \eqref{eq:generic_dyn}, \eqref{eq:utheta} flying at
$s^*=16$~m/s. It uses the
heading controller \eqref{eq:omega_control} with $k_\omega=2.5$~s$^{-1}$ and the
feedforward \eqref{eq:ff}. Unless stated otherwise, the initial heading
is aligned with the
reference ($\tilde\theta(0)=0$) and \eqref{eq:omega_control} is applied
without a turn-rate limit. The temporal layer uses $\kappa=0.8$~s$^{-1}$,
$\nu_{\max}=1.8$, $b=0.05$ and
$\vartheta=0.9$. These values satisfy the conditions of Lemma~\ref{lem:zeta}
also in the windy scenarios.
The target is at the origin, and a drone is considered to have arrived when it
enters the ball of
radius $\delta=1$~m, at the entry time $t_\delta$. The arrival time that we
report is $t_a:=t_\delta+\eta(p(t_\delta))$, i.e., the entry time plus the
residual time-to-go. This residual is at most $\delta(1+\xi)/s^*$ by
\eqref{eq:eta_gen}, and under wind it is a nominal value and not the actual
remaining time.

Before take-off, the parameter of the family is found by bisection, since the
time-to-go at $p_0$ is monotone in it (Lemma~\ref{lem:rot_fits}), and the
function $\xi$ of the chosen field is tabulated once, from its closed form or by
integrating \eqref{eq:D_ode}. In flight, each update interpolates $\xi$ at the current bearing,
after which $\eta$, $L_\perp\eta$ and the feedforward \eqref{eq:ff} follow in
closed form; for
$|\iota|<10^{-4}$~rad, the expansions of Lemma~\ref{lem:scale_forms} replace the
expressions whose denominators vanish on the arrival ray. The command is
recomputed from the current state every $10$~ms, as a $100$~Hz autopilot would
do, and no trajectory is planned or stored. The single-UAV missions are
integrated with the forward Euler method and a $10$~ms step; in the multi-robot
missions, the turn rate is held over each control period and each unicycle moves
along the corresponding circular arc.

\subsection{Time assignment on three base fields}\label{subsec:sim_assign}

We first fly one drone with each of three base fields of
Section~\ref{sec:rotation}: the circular arc flow and the stable node with
$k=2$, each rotated as in Definition~\ref{def:rot_family}, and the confined
field with $n=1$, assigned through $\gamma$. The missions start from different
positions and are all assigned to the same arrival time, $T_d=100$~s, between
$4.1$ and $5.0$ times the straight-line time $\|p_0\|/s^*$.
Table~\ref{tab:missions} summarizes them.

\begin{table}[!t]
\caption{Assigned missions of Fig.~\ref{fig:misiones}
($\eta_\sigma(p_0)=T_d=100$~s), with the final-heading error
$\Delta\theta:=|\theta(t_\delta)-\angle\hat v^*|$.}
\label{tab:missions}
\centering
\footnotesize
\setlength{\tabcolsep}{3pt}
\renewcommand{\arraystretch}{1.15}
\begin{tabular*}{\columnwidth}{@{\extracolsep{\fill}} l c c c c c @{}}
\hline
Field & $\max|e|$ & $t_a-T_d$ & $\Delta\theta$ & $\max|\omega|$ & $\max\|p\|$ \\
 & [ms] & [ms] & & [rad/s] & [m] \\
\hline
Circular & $4$ & $0$ & $0.12^\circ$ & $0.051$ & $645$\\
Node, $k=2$ & $3$ & $0$ & $0.00^\circ$ & $0.197$ & $898$\\
Confined, $n=1$ & $5$ & $2$ & $0.00^\circ$ & $0.440$ & $320$\\
\hline
\end{tabular*}
\end{table}

\begin{figure*}[!t]
    \centering
    \includegraphics[width=\textwidth]{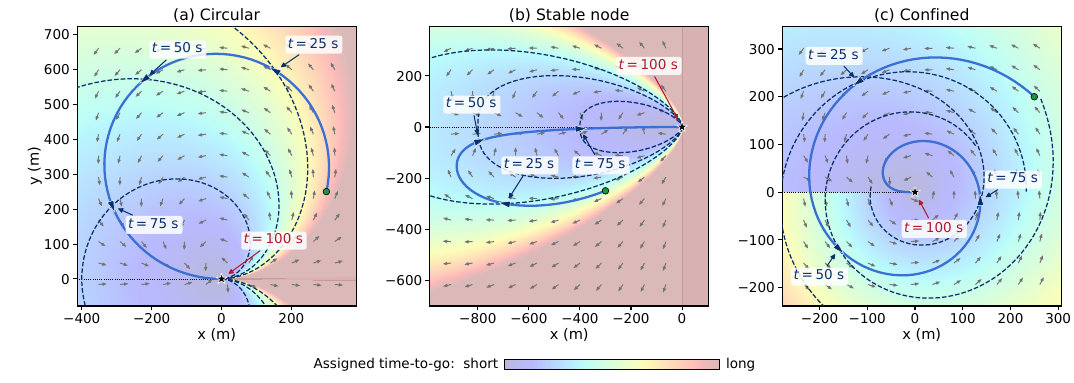}
    \caption{Time assignment on three base fields for a drone that flies at
    $s^*=16$~m/s, all assigned to $T_d=100$~s (Table~\ref{tab:missions}):
    (a)~circular, $p_0=(300,250)$~m, $a=0.0392$,
    $\iota_c=1$, $\delta_\phi=0.05$; (b)~stable node with $k=2$,
    $p_0=(-300,-250)$~m, $a=0.9578$, $\iota_c=0.15$, $\delta_\phi=0.05$;
    (c)~confined with $n=1$, $p_0=(250,200)$~m, $\gamma=1.4184$,
    $\iota_{\mathrm{cap}}=0.6$. Each panel shows the trajectory (blue) from
    $p_0$ (green dot) over the heat map of the assigned $\eta$ and the gray
    arrows of $\hat f$; the uniform color marks the points outside the domain
    of the member or beyond the scale. At the three labelled instants, the
    vehicle (triangle along its heading) lies on the target isochrone
    $\eta(p)=T_d-t$ (dashed), and it reaches the target at $t=T_d$. In (c),
    $\eta$ is shown on the sheet of the last turn and each isochrone on the
    sheet that contains the vehicle.}
    \label{fig:misiones}
\end{figure*}

Fig.~\ref{fig:misiones} shows the three missions. With the circular base, the
drone must spend $100$~s on a trip that would take $24$~s in a straight line:
the assigned member sends it away from the target, up to $645$~m, and brings it
back along a wide arc that ends tangent to the arrival ray. The node member
moves out to about $900$~m and remains in its domain, the half-plane $x<0$. At
each marked instant, every drone lies on its target isochrone $\eta=T_d-t$,
which is the geometric content of Theorem~\ref{thm:assign}, and all of them
arrive on time and aligned with $\hat v^*$, as Theorem~\ref{thm:rot_any}
predicts (Table~\ref{tab:missions}). Since each field was chosen so that the
timing error starts at zero, the temporal layer is practically idle, and the
arrival errors below $5$~ms and final headings within $0.15^\circ$ of
$\hat v^*$ are due to the time discretization, which does not separate the
integration and the sampled-control errors. In the two rotated missions, the
paths are lengthened from bases with $\alpha_b=1$, so Theorem~\ref{thm:rot_any}
bounds the turn rate, which indeed stays below $0.2$~rad/s.

The confined drone obtains its delay with turns instead of distance
(Section~\ref{subsec:examples}). It winds almost one and a half turns around the
target without leaving the initial disc, as in a holding pattern, and captures
the arrival ray only at the end, from the radius $r_c\approx82$~m given by the
integral in \eqref{eq:r_capture}. This capture is the most demanding maneuver of
all missions, with a peak of $0.44$~rad/s about $65$~m from the target, above
the value $g\tan30^\circ/s^*\approx0.35$~rad/s of a $30^\circ$ bank limit, which
is the limit used in Section~\ref{subsec:sim_schedule}.
With this limit, the rotated missions are unchanged, while the confined drone
saturates during $5.8$~s of its last $6$~s and arrives $0.25$~s late and
$10^\circ$ off the final heading: the corresponding turn radius,
$s^*/\omega_{\max}\approx45$~m, leaves this capture radius without the margin
that \eqref{eq:r_capture} requires.

\subsection{Multi-robot coordination}\label{subsec:sim_multi}

\begin{figure*}[!t]
    \centering
    \includegraphics[width=\textwidth]{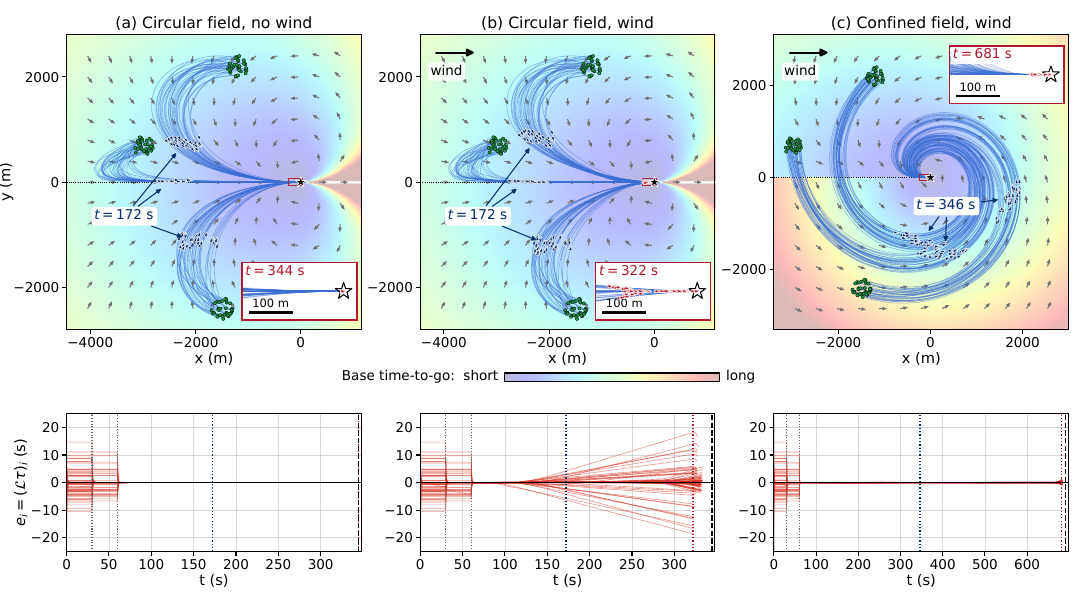}
    \caption{Simultaneous arrival of $100$ drones with $s_i^*\in[12,16]$~m/s,
    launched from three areas in three batches at $0$, $30$ and $60$~s, with
    planning errors $\Delta_i\sim\mathcal N(0,\sigma^2)$, $\sigma=1$~s.
    (a)~Circular field without wind. (b)~The same mission with a constant wind
    of $1.5$~m/s towards $+x$, parallel to the arrival ray (black arrow).
    (c)~Confined field \eqref{eq:phi0_stack} ($n=1$,
    $\iota_{\mathrm{cap}}=0.6$) with the same wind. Top: start positions (green
    dots), trajectories, and the drones with their headings (triangles) at the
    two labelled instants: half way through the mission (dark blue) and, in the
    inset that zooms on the target, when the first drone arrives (red). The heat
    map is the base time-to-go and the gray arrows are the base field (in (c),
    $\gamma_b=1.2$ on the sheet of the last turn). Bottom: consensus errors
    $e_i(t)=(\mathcal L\tau)_i$ on a common scale. The dotted lines mark the
    take-offs of the second and third batches (gray) and the two instants of
    the top row, and the dashed line marks $T^\star$.}
    \label{fig:cons_swarm}
\end{figure*}

We now simulate a swarm of $100$ drones with cruise speeds $s_i^*$ drawn
uniformly from $[12,16]$~m/s. The drones start from three areas, discs of radius
$200$~m centered between $2.5$ and $3.1$~km from the target, in which the
positions are drawn uniformly (Fig.~\ref{fig:cons_swarm}), and each area
launches its batch at $t_{L,i}\in\{0,30,60\}$~s. We fly the mission on the circular field without and
with wind, and on the confined field with wind. Each drone uses the setup of
Section~\ref{subsec:sim_setup} with its own speed and $\nu_{\max}=1.7$, so that
Lemma~\ref{lem:zeta} also holds for the slowest drone flying into the wind. The
drones exchange scalars over the symmetrized graph of the $4$ nearest neighbors
of their initial positions, to which we add the shortest link between the first
and the second areas and between the second and the third ones, so that it is
connected. All the neighbors of 96 drones belong to their own batch.
One feature goes beyond the statements of Section~\ref{sec:multi} without
changing the arguments, which are made drone by drone. The time-to-go
$\eta_i=\ell_i/s_i^*$ of a drone that has not taken off yet remains constant, so
the drones agree on the remaining time to arrival
$\tau_i:=\eta_i(p_i)+\max(t_{L,i}-t,0)$, which decreases at one second per
second both on the ground and in flight. The max-consensus
\eqref{eq:max_consensus} then runs on $T_i:=t_{L,i}+\eta_{b,i}(p_{0,i})$, each
drone is assigned $\eta_i(p_{0,i})=T^\star-t_{L,i}$, and the reactive law uses
$e_i=(\mathcal L\tau)_i$. On the circular field, each drone takes
$\delta_\phi=0.05$ and the largest
$\iota_c\in\{1,0.6,0.35,0.2,0.1,0.05,0.03\}$ for which its family reaches the
assigned time. Each drone broadcasts $\tau_i$ and its rate
$\dot\tau_i$, which equals $-1$ on the ground, and a drone that has arrived
stays in the graph with $\tau_i=t_{a,i}-t$. To give the reactive layer something
to correct, the drones plan with inaccurate data
($\eta_i(p_{0,i})=T^\star-t_{L,i}+\Delta_i$ with
$\Delta_i\sim\mathcal N(0,\sigma^2)$ and $\sigma=1$~s). Theorem~\ref{thm:sync}
does not cover this case, and Proposition~\ref{prop:consensus} must handle it.

Fig.~\ref{fig:cons_swarm}(a) shows the circular mission without wind. The
max-consensus converges to $T^\star=344.5$~s in 15 rounds, within
the 19 rounds that the diameter of the graph allows, and, as stated in
Theorem~\ref{thm:sync}, every drone is assigned a member with $a_i\ge0$, the one
that sets $T^\star$ flying its base field. Without planning errors, the hundred
drones arrive within a fraction of a millisecond of each other with no
communication in flight. With planning errors, they take off with disagreements
of up to 5.8~s. A waiting drone keeps its error while its neighbors also
wait, since their $\tau_j$ decrease at the same rate as its own $\tau_i$. The
drones whose neighbors all belong to their batch bring their errors below
$0.1$~s within 7~s of their take-off, and the whole swarm does so
5~s after the last take-off. Only then does the requested turn rate
spike, up to 1.21~rad/s, above the $30^\circ$ bank limit
$g\tan30^\circ/s_i^*\in[0.35,0.47]$~rad/s for 64 of the
$100$ drones, during at most 1.16~s each; beyond $5$~s after each take-off
it stays below 0.19~rad/s. The disagreement $V$ does not increase
(Proposition~\ref{prop:consensus}), and the swarm arrives within 0.05~s
(0.12~s with the turn-rate limit), although the batches leave $60$~s
apart, because the later ones receive shorter members: in the inset of
Fig.~\ref{fig:cons_swarm}(a), all the drones are at the target when the first
one arrives. The common arrival comes 0.14~s before $T^\star$, since the
proposition drives agreement and not a prescribed time.

\subsection{Wind}\label{subsec:sim_unicycle}
Fig.~\ref{fig:cons_swarm}(c) repeats the mission on the confined field with a
constant wind of $1.5$~m/s blowing towards $p_d$ along the arrival ray. Each
drone maintains its airspeed and the guidance commands its course over the
ground, so its ground speed $s_i$ varies with the course and each $\tau_i$
drifts at the rate $1-s_i/s_i^*$. As Remark~\ref{rem:consensus_limits}
anticipates, the drift can be offset only where the drones retain timing
sensitivity. On the confined field they retain it along the whole spiral and
approach the arrival ray only in the final capture ($\lambda_i<0.5$ during
about 11~s per drone). The disagreement created there is small, so $V$
still decays and the swarm arrives within 2.6~s after more than
eleven minutes in the wind (2.6~s with the turn rate limited to
$g\tan30^\circ/s_i^*$). The same wind on the circular mission
(Fig.~\ref{fig:cons_swarm}(b)), whose second batch flies more than three
minutes along the arrival ray, makes $V$ grow instead. The local errors
(corrected after the take-offs) open in a fan pattern as the drones reach the
arrival ray, and the arrival spreads over 11.7~s (11.8~s
with the turn rate limited): when the first drone arrives, the last one is
still about 200~m away (inset of Fig.~\ref{fig:cons_swarm}(b)). In this
scenario, shortening the low-sensitivity final approach reduces the accumulated
wind-induced disagreement.

The wind also shifts the arrival of the whole swarm, about 9~s early on
the confined field and between 11 and 23~s early on
the circular one. This common drift is
invisible to the reactive law, which regulates only differences between
times-to-go, and removing it
requires a time-to-go computed with the ground speed, i.e., an estimate of the
wind.

\subsection{Arrival schedules and final headings}\label{subsec:sim_schedule}

We finally simulate the two missions of Corollary~\ref{cor:schedule} with three
fixed-wing UAVs with cruise airspeeds $s_i^*=16$, $14$ and $15$~m/s and a bank angle limited to $30^\circ$,
so that
$|\omega_i|\le g\tan30^\circ/s_i^*\simeq0.4$~rad/s. The UAVs start about $1$~km to the left of the target, in the upper, middle and
lower parts of $\Omega$, with headings $0^\circ$, $+45^\circ$ and $-45^\circ$,
respectively, far from their references. Each one runs the guidance of
Section~\ref{subsec:sim_setup} and exchanges two scalars with its neighbors,
namely its remaining time to arrival and its rate (Section~\ref{sec:multi}).
Before starting, the UAVs run the max-consensus
\eqref{eq:max_consensus} and each one selects its member by bisection. The
times-to-go carry planning errors of up
to 1.7~s, which the reactive law has to remove in flight.

\begin{figure*}[!t]
    \centering
    \includegraphics[width=\textwidth]{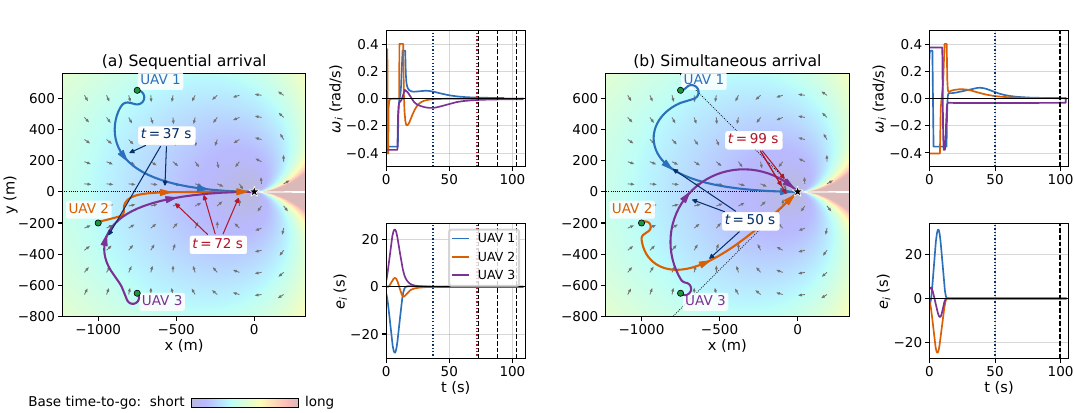}
    \caption{Simulated missions of Corollary~\ref{cor:schedule} with three
    fixed-wing UAVs ($s_i^*=16$, $14$, $15$~m/s,
    $|\omega_i|\le g\tan30^\circ/s_i^*$, initial headings $0^\circ$,
    $+45^\circ$, $-45^\circ$). (a)~Sequential arrival every $\Delta T=15$~s in
    the order UAV~2, UAV~1, UAV~3, over the path UAV~2--UAV~1--UAV~3.
    (b)~Simultaneous arrival with final headings $0^\circ$, $+45^\circ$ and
    $-45^\circ$, over the complete graph, each UAV on its own circular field
    turned by $\beta_i$ as in \eqref{eq:field_turn}. For each mission, the left
    panel shows the trajectories (one color per UAV) from the green dots, over
    the heat map of the time-to-go of the unturned base field (gray arrows:
    base field; dotted lines: arrival axes), and the UAVs with their headings
    (triangles) at the two labelled instants: half way through the mission and
    $5$~s before the first arrival. The right
    panels show $\omega_i(t)$ and the consensus errors \eqref{eq:e_schedule},
    with $\tau^*=0$ in (b); the dashed lines are the slots $T^\star+\tau_i^*$
    and the dotted lines are the two instants of the left panel.}
    \label{fig:schedule}
\end{figure*}

In the sequential mission shown in Fig.~\ref{fig:schedule}(a), the UAVs exchange
their times-to-go along the communication path UAV 2–UAV 1–UAV 3, which follows the arrival order. Since this path has a diameter of 2, the max-consensus
algorithm converges to $T^\star=73.3$~s within two rounds. At the start,
the UAVs turn towards their references at the turn-rate limit for up to
12~s, and the
disagreements $e_i=(\mathcal L(\eta-\tau^*))_i$ reach 28~s while their
times-to-go are far from their slots. Note that the analysis of
Section~\ref{sec:unicycle} does not cover this saturated regime
(Remark~\ref{rem:turn_limits}). The consensus removes the disagreements within
35~s, after which
$|e_i|<0.1$~s and the turn rates settle to the small values of the assigned
members. The UAVs arrive $15.000$~s apart, in the prescribed order and within
$0.02^\circ$ of $\hat v^*$, but the
whole schedule comes 4.7~s after $T^\star+\tau_i^*$. The reactive law
regulates only the
differences $\eta_i-\eta_j-(\tau_i^*-\tau_j^*)$, so the delay accumulated in the
initial turns and
the planning errors shift the schedule as a whole, as item~3 of
Corollary~\ref{cor:schedule}
allows. Each UAV that has arrived remains in the graph with $\eta_i=t_{a,i}-t$
and becomes the clock of
the ones that follow.

The simultaneous mission of Fig.~\ref{fig:schedule}(b) starts from the same
positions and headings,
now over the complete graph, so the max-consensus settles in one round on
$T^\star=99.5$~s. Each
UAV flies its own circular field turned by
$\beta_i\in\{0^\circ,+45^\circ,-45^\circ\}$, and the
three streamlines cross while the UAVs are still far from the target. The
initial disagreement is
removed within 14~s, and the three UAVs arrive within a fraction of a
microsecond of each other,
4.6~s after $T^\star$, each one aligned with its own final heading within
$0.11^\circ$. The
turned fields do not interfere with the consensus, since the times-to-go are
invariant under the
turn \eqref{eq:field_turn}.

\section{Conclusions and future work}\label{sec:conclusion}
We have presented time-aware guiding vector fields for robots that regulate
their arrival time through steering alone. Under the nominal speed and an
aligned initial heading, a robot arrives on time with the prescribed final
heading (Theorems~\ref{thm:assign}--\ref{thm:unicycle}), and a team arrives
simultaneously at a time chosen by a max-consensus (Theorem~\ref{thm:sync}); a
nonzero initial disagreement does not increase, but it need not vanish before
arrival (Proposition~\ref{prop:consensus}). Simulations with up to one hundred
fixed-wing drones illustrate these results.

The analysis does not model turn-rate limits (Remark~\ref{rem:turn_limits}) or
wind, which in simulation shifts the arrival of the whole team and creates
disagreements that are not recovered near the arrival rays
(Remark~\ref{rem:consensus_limits}). The explicit families rely on scale
invariance (Remark~\ref{rem:generic_limits}), and the method coordinates times,
not positions, so the separation between robots is left to the planning
(Section~\ref{subsec:collision}). Future work will combine the temporal layer
with separation guarantees, extend the exact results to initial headings that
are not aligned, include turn-rate limits in the analysis, estimate the wind to
compute the time-to-go with the ground speed.

\appendices
\section{Proof of Lemma~\ref{lem:zeta}}\label{app:lemma2}
Item~1: for $e\le0$, $\nu\ge0$ and
$2L_\parallel\eta+\lambda\nu\le-2|L_\parallel\eta|+\nu_{\max}<0$, so
$-\lambda\nu(2L_\parallel\eta+\lambda\nu)\ge0$; for $e>0$, $|\nu|<\Gamma$,
$\lambda\le1$ and
$(\Gamma+|L_\parallel\eta|)^2=(L_\parallel\eta)^2+\vartheta((L_\perp\eta)^2+b^2)$
give $|\nu|(2|L_\parallel\eta|+\lambda|\nu|)\le\vartheta((L_\perp\eta)^2+b^2)$,
hence $D\ge
(L_\perp\eta)^2-\vartheta((L_\perp\eta)^2+b^2)\lambda\ge(1-\vartheta)(L_\perp\eta)^2$.

Item~2: substituting $\tan(\zeta/2)$ in the constraint gives
$(L_\parallel\eta+\dot\eta_d)\tan^2(\zeta/2)-2L_\perp\eta\tan(\zeta/2)+(\dot\eta_d-L_\parallel\eta)=0$,
whose root vanishing with $\dot\eta_d-L_\parallel\eta=\lambda\nu$ is
\eqref{eq:zeta_def}; if $L_\perp\eta=0$ then $\lambda=0$ and
$\dot\eta_d=L_\parallel\eta$, solved by $\zeta=0$; if $e=0$ then $\nu=0$.

Item~3: divide numerator and denominator of \eqref{eq:zeta_def} by
$L_\perp\eta$, use $\sqrt D=|L_\perp\eta|\sqrt Q$ and
$\lambda/L_\perp\eta=L_\perp\eta/((L_\perp\eta)^2+b^2)$; the denominator is
bounded below by $b^2$ and $Q$ away from zero.

Item~4: it follows from item~3, $|\arctan x|\le|x|$ and $1+\sqrt Q\ge2$ (resp.
$\ge1+\sqrt{1-\vartheta}$).

\section{Proof of Lemma~\ref{lem:scale_forms}}\label{app:lemma3}

Along the flow $dr/d\iota=r\cot\varphi_0$, so the remaining arc length from
$(r,\iota)$ is
$r\int_{\iota_d}^{\iota}\exp(-\int_v^\iota\cot\varphi_0)/\sin\varphi_0(v)\,dv=:rI(\iota)$,
finite by assumption, and $\sin\varphi_0 I'+\cos\varphi_0I=1$;
\eqref{eq:eta_gen} follows with $\xi=I-1$.

With $\nabla\eta=\frac{1+\xi}{s^*}\hat e_r+\frac{\xi'}{s^*}\hat e_\iota$ and the
projections of $\hat f,\hat f^\perp$ on $(\hat e_r,\hat e_\iota)$,
\eqref{eq:D_ode} gives $L_\parallel\eta=-1$ and \eqref{eq:B_gen};
\eqref{eq:G_gen} follows from $1-\cos\varphi_0=2\sin^2(\varphi_0/2)$.

Positivity of $\xi$ is $I>1$, i.e., the arc is longer than the chord.

For the expansions, let $\iota_d=0$ and let $\varphi_0$ be odd and $
\mathcal C^3$ with $\alpha_0>0$. Then $\varphi_0(\iota)=\alpha_0\iota+
\mathcal O(\iota^3)$, so $\sin\varphi_0=\alpha_0\iota+\mathcal O(\iota^3)$ and
$1-\cos\varphi_0=\tfrac{\alpha_0^2}{2}\iota^2+\mathcal O(\iota^4)$. Write
$\xi=d_2\iota^2+\rho$ with $d_2:=\tfrac{\alpha_0^2}{2(2\alpha_0+1)}$.
Substituting into \eqref{eq:D_ode}, the terms of order $\iota^2$ cancel and
$\rho$ solves $\sin\varphi_0\,\rho'+\cos\varphi_0\,\rho=g$ with $g=
\mathcal O(\iota^4)$. The homogeneous solutions of this equation are unbounded as
$\iota\to0$, so the bounded solution is
$\rho(\iota)=\int_0^\iota\exp(-\int_v^\iota\cot\varphi_0)\,g(v)/\sin\varphi_0(v)\,dv$,
as for $I$ above. For small $\iota>0$, the exponential is at most $1$ and
$g(v)/\sin\varphi_0(v)=\mathcal O(v^3)$, hence $\rho=\mathcal O(\iota^4)$.
Finally, substituting the expansions of $\xi$, $\cos\varphi_0$ and
$\sin\varphi_0$ into \eqref{eq:B_gen} gives the expansion of $L_\perp\eta$.

\section{Proof of Lemma~\ref{lem:confine}}\label{app:lemma4}

The sign follows from Lemma~\ref{lem:zeta},
$\operatorname{sgn}\nu=-\operatorname{sgn}e$ and
$\operatorname{sgn}L_\perp\eta=-\operatorname{sgn}\iota$
(Lemma~\ref{lem:scale_forms}).

For $e\le0$, $0\le\nu<\nu_{\max}$ and $Q\ge1$ give
$|\tan(\zeta/2)|<\nu_{\max}/(2|L_\perp\eta|)$, and \eqref{eq:G_gen} gives
$\nu_{\max}/(2|L_\perp\eta|)<\cot(|\varphi_0|/2)$, i.e.,
$|\zeta|<\pi-|\varphi_0|$; then
$\operatorname{sgn}\varphi=\operatorname{sgn}\iota$ with
$|\varphi|=|\varphi_0|+|\zeta|\in(0,\pi)$ and \eqref{eq:polar} gives
$\frac{d}{dt}|\iota|<0$.

For $e>0$, $|\nu|<\Gamma\le\sqrt{\vartheta((L_\perp\eta)^2+b^2)}$ and
$Q\ge1-\vartheta$ give
$|\tan(\zeta/2)|<\sin\alpha_\vartheta/(1+\cos\alpha_\vartheta)$, i.e.,
$|\zeta|<\alpha_\vartheta$; now
$\varphi=\operatorname{sgn}(\iota)(|\varphi_0|-|\zeta|)$, so $|\iota|$ decreases
whenever $\varphi_0(|\iota|)>\alpha_\vartheta$, and the bound follows by the
last-crossing argument.

\section{Proof of Lemma~\ref{lem:J}}\label{app:lemma6}

Finiteness and $r_\varphi\to0$ follow from $\cot x\ge1/x-x$ on $(0,\pi/2)$ and
the two-sided linear bounds near $0$; $J[\varphi_0]=\eta(p_0)$ is
\eqref{eq:eta_gen}.

For the monotonicity let $\varphi_z:=\varphi_1+z\psi$,
$\psi:=\varphi_2-\varphi_1\ge0$. Differentiating under the integral sign and
exchanging the order of integration,
\[
    \frac{dJ[\varphi_z]}{dz}=\int_0^{\iota_0}\frac{\psi(v)\big[s^*\tau_z(v)-r_z(v)\cos\varphi_z(v)\big]}{s^*\sin^2\varphi_z(v)}\,dv,
\]
where $\tau_z(v):=\int_0^v r_z/(s^*\sin\varphi_z)$.

The planar curve $v\mapsto r_z(v)[-\cos v,\sin v]^\top$ has speed
$r_z/\sin\varphi_z$ with respect to $v$, so $s^*\tau_z(v)$ is its length from
$v$ to $p_d$, which is at least the chord $r_z(v)$; the bracket is therefore
non-negative. Moreover, $r_z>0$ and $\cos\varphi_z<1$ on $(0,\iota_0]$, so the
bracket is at least $r_z(1-\cos\varphi_z)>0$ there. Hence
$dJ[\varphi_z]/dz\ge0$, with strict inequality if $\psi>0$ on a set of positive
measure. Integrating over $z\in[0,1]$ gives both monotonicity claims.

For the last claim, fix $v\in(0,\iota_0]$. On $[v,\iota_0]$ the functions
$\varphi_n$ take values in a compact subset of $(0,\pi)$, so
$\int_v^{\iota_0}\cot\varphi_n\to\int_v^{\iota_0}\cot\varphi$ by bounded
convergence. The integrand of $J[\varphi_n]$ therefore converges pointwise to
that of $J[\varphi]$. Since $\cot$ is decreasing and $\sin$ is concave on
$(0,\pi)$, this integrand is at most
$r_{\varphi_+}/(s^*\min(\sin\varphi_-,\sin\varphi_+))$, which is integrable by
the bounds of the first part. The claim follows by dominated convergence.

\section{Proof of Lemma~\ref{lem:rot_fits}}\label{app:lemma7}

$H$ is odd with $H(\iota)=\iota^3/\iota_c^3+\mathcal O(\iota^5)$, so both
branches satisfy $\varphi_a-\varphi_b=\mathcal O(\iota^3)$, giving
$\varphi_a(0)=0$ and $\varphi_a'(0)=\alpha_b$; positivity for $a<0$ follows from
$\iota^2/(\iota^2+\iota_c^2)<1$ and $a\ge-1$, and $\varphi_a<\pi$ holds on
$(0,\bar\iota)$ by definition.

Item~1: for $a\ge0$, $0<H<1$ and $\varphi_b\le \bar\varphi$ on $(0,|\iota_0|]$
give $\varphi_a-\varphi_b=aH(\bar\varphi-\varphi_bH)\ge0$ there. In both
branches, $\varphi_a(\iota)/\iota$ is continuous and positive on $(0,|\iota_0|]$
and tends to $\alpha_b>0$ as $\iota\to0$. It therefore extends to a continuous
positive function on the compact interval $[0,|\iota_0|]$, whose minimum is
positive.

Item~2: for each $\iota\in(0,|\iota_0|]$, $a\mapsto\varphi_a(\iota)$ is
continuous and strictly increasing, because $\partial\varphi_a/\partial a$
equals $\varphi_b\,\iota^2/(\iota^2+\iota_c^2)>0$ for $a<0$ and
$H(\bar\varphi-\varphi_bH)\ge\bar\varphi H(1-H)>0$ for $a>0$. Hence the
parameters with $\varphi_a<\pi$ on $(0,|\iota_0|]$ (equivalently, with
$|\iota_0|<\bar\iota$) form an interval that contains $[-1,0]$. Each of its
members is admissible in the sense of Lemma~\ref{lem:J} by item~1 and
$\varphi_a(\iota)/\iota\to\alpha_b$, so $\eta_a(p_0)=J[\varphi_a]$ is strictly
increasing on this interval by the strict part of that lemma. For the
continuity, let $a_n\to a$ in this interval. Then $\varphi_{a_n}\to\varphi_a$
pointwise and $\varphi_{-1}\le\varphi_{a_n}\le\varphi_{a_+}$, where
$a_+:=\sup_na_n$ belongs to the interval. The last claim of Lemma~\ref{lem:J}
gives $J[\varphi_{a_n}]\to J[\varphi_a]$.

Item~3: for $a=-1$, $\varphi_a=\varphi_b\,\iota_c^2/(\iota^2+\iota_c^2)\to0$
pointwise as $\iota_c\to0$, so $\cot\varphi_a\to\infty$, the streamline
collapses onto the segment $p_0p_d$ and $\eta_{a=-1}(p_0)\to\|p_0\|/s^*$; for
$a=1$ and $\iota_c$ small enough, $H\ge1-\epsilon$ on $[\iota_0/2,\iota_0]$, so
$\varphi_a\ge \bar\varphi-\mathcal O(\epsilon)$ there and $r(v)\ge
r_0e^{\cot(\delta_\phi')(\iota_0-v)}$ with $\delta_\phi'\to0$ as
$\delta_\phi\to0$, whence $\eta_a(p_0)\to\infty$. Continuity in $a$ and the
intermediate value theorem give the claim.

\section{Proof of Proposition~\ref{prop:consensus}}\label{app:prop2}

Lemma~\ref{lem:zeta} uses only the scalar value of the timing error and the sign
property
$e\nu(e)<0$, so it applies to \eqref{eq:e_multi}, and each drone obeys
\eqref{eq:eta_multi} with $\nu_i=\nu(e_i)$.

Item~1. Since $\mathcal L\mathbf 1=0$,
$\dot V=\eta^\top\mathcal L\dot\eta=\sum_i\lambda_ie_i\nu(e_i)\le0$.

Item~2. Let $\bar\eta$ be the mean of the $\eta_i$. Since
$\eta^\top\mathcal L\eta\ge\mu_2\|\eta-\bar\eta\mathbf 1\|^2$, one has
$\|\eta-\bar\eta\mathbf 1\|\le\sqrt{2V/\mu_2}$, hence
$|\eta_i-\eta_j|\le|\eta_i-\bar\eta|+|\eta_j-\bar\eta|\le2\sqrt{2V/\mu_2}$.

Item~3. Let $\mu_N$ be the largest eigenvalue of $\mathcal L$,
$\bar E:=\sqrt{2\mu_NV(t_1)}$, $\Gamma_{\min}:=-1+\sqrt{1+\vartheta b^2}$ and
\[
    k:=\frac1{\bar E}\min_{G\in\{\nu_{\max},\,\Gamma_{\min}\}}
    G\tanh\frac{\kappa\bar E}{2G},
\]
with $k:=\kappa/2$ if $\bar E=0$. Since $\tanh x\le x$ and $\tanh x/x\to1$ as
$x\to0$, we have $k\in(0,\kappa/2]$ and $k\to\kappa/2$ as $V(t_1)\to0$. On
$\mathbf 1^\perp$ one has $\mu_2\mathcal L\le\mathcal L^2\le\mu_N\mathcal L$, so,
by item~1, $|e_i|^2\le\|\mathcal L\eta\|^2=\eta^\top\mathcal L^2\eta\le2\mu_NV\le
\bar E^2$ for $t\ge t_1$. On $|e|\le\bar E$ the concavity of $\tanh$ gives
$|\nu(e)|\ge k|e|$, using that $G\mapsto G\tanh(\kappa\bar E/2G)$ is increasing
and $\Gamma\ge\Gamma_{\min}$. Hence on $[t_1,t_2]$,
$\dot V\le-\lambda_{\min}k\,\eta^\top\mathcal L^2\eta\le-2\lambda_{\min}k\mu_2V$,
which integrates to \eqref{eq:V_rate}.

Finally, $|\nu(e)|\le\frac{\kappa}{2}|e|$ and $\lambda_i\le1$ give
$\dot V=\sum_i\lambda_ie_i\nu(e_i)\ge-\frac{\kappa}{2}\eta^\top\mathcal L^2\eta
\ge-\kappa\mu_NV$, which integrates to the lower bound
$V(t)\ge V(0)e^{-\kappa\mu_Nt}$ stated after the proposition.

\bibliographystyle{IEEEtran}
\bibliography{bibliografia}

\end{document}